\pdfoutput=1
\documentclass[letterpaper]{article}
\usepackage[preprint]{aaai2027}
\usepackage[hyphens]{url}
\usepackage{graphicx}
\usepackage{natbib}
\usepackage{caption}
\usepackage{booktabs}
\usepackage{array}
\usepackage{multirow}
\usepackage{amsmath}
\usepackage{amssymb}
\usepackage[breakable,skins]{tcolorbox}

\newcommand{\mstd}[2]{#1\,($\pm$#2)}
\newcommand{\bmstd}[2]{\textbf{#1}\,($\boldsymbol{\pm}\mathbf{#2}$)}
\newcommand{\ustd}[2]{\underline{#1\,($\pm$#2)}}
\newtcolorbox{promptbox}[1]{
    breakable,
    enhanced,
    colback=black!2.5,
    colframe=black!25,
    boxrule=0.5pt,
    arc=2pt,
    left=6pt,
    right=6pt,
    top=4pt,
    bottom=4pt,
    toptitle=2.5pt,
    bottomtitle=2.5pt,
    colbacktitle=black!7,
    coltitle=black!85,
    fonttitle=\sffamily\bfseries\footnotesize,
    titlerule=0.4pt,
    title={#1},
    before skip=6pt,
    after skip=6pt
}

\title{RTLStrategist: Task-Adaptive and Revisable Workflow Strategies for Multi-Agent RTL Generation}

\author{
    Shukai Liu\textsuperscript{\rm 1,\rm 2,\rm 3},
    Yu Zhou\textsuperscript{\rm 4},
    Qimin Xu\textsuperscript{\rm 1,\rm 2,\rm 3}\corresponding,
    Siyu Wang\textsuperscript{\rm 1,\rm 2,\rm 3},
    Cailian Chen\textsuperscript{\rm 1,\rm 2,\rm 3},
    Xinping Guan\textsuperscript{\rm 1,\rm 2,\rm 3}
}
\affiliations{
    \textsuperscript{\rm 1}\,School of Automation and Intelligent Sensing, Shanghai Jiao Tong University\\[2pt]
    \textsuperscript{\rm 2}\,Key Laboratory of System Control and Information Processing, Ministry of Education of China\\[2pt]
    \textsuperscript{\rm 3}\,Shanghai Key Laboratory for Perception and Control in Industrial Network Systems\\[2pt]
    \textsuperscript{\rm 4}\,School of Electrical Engineering, Shanghai Jiao Tong University\\[4pt]
    \{liushukai, st\_eleven, qiminxu, y\_wsy09, cailianchen, xpguan\}@sjtu.edu.cn
}

\begin{document}
\maketitle

\begin{abstract}
Generating register-transfer-level (RTL) code requires more than syntactic correctness: circuits must preserve their interfaces and satisfy width and signedness, reset, cycle-level timing, protocol, and storage semantics. EDA-grounded agents use simulation, synthesis, and formal feedback to repair RTL, but reliability also depends on workflows that determine circuit representations, evidence acquisition, and semantic repair targets. Misalignment between task requirements and predefined workflows can yield non-diagnostic evidence, redundant tool invocations, or misdirected repair actions. We present RTLStrategist, which makes workflow design task-adaptive and revisable in response to execution feedback. A compact Strategy Planner predicts and revises a typed RTL Strategy Sketch encoding semantic risks, evidence utility, resources, constraints, and workflow family. A higher-capacity Workflow Realizer maps each strategy to a typed WorkflowSpec that orchestrates specialized agents and EDA tools under budget constraints. Upon execution failure, EDA evidence guides either bounded inner-loop RTL repair under the current workflow or outer-loop replanning that revises the strategy and regenerates the WorkflowSpec. Supervised fine-tuning (SFT) learns schema-valid initial strategies and feedback-conditioned revisions, while Group Relative Policy Optimization with Controlled Field Attribution (GRPO-CFA) combines group-relative sketch credit with field-localized advantages derived from matched single-field executions. Across three RTL benchmarks, RTLStrategist establishes a new state of the art among the evaluated agentic RTL systems, achieving a macro-average Pass@1 of 84.11\% and outperforming the best-performing external MAS baseline by 10.16 percentage points. On VerilogEval-v2-ext, RTLStrategist achieves 94.58\% Pass@1 while using 60.4\% fewer raw model tokens than that baseline.
\end{abstract}

\begin{links}
    \link{Code}{https://github.com/IWIN-xCPS/RTLStrategist}
\end{links}

\begin{table*}[t]
    \centering
    \small
    \setlength{\tabcolsep}{7pt}
    \renewcommand{\arraystretch}{1.0}
    \begin{tabular}{@{}>{\raggedright\arraybackslash}p{0.16\textwidth}
                       >{\raggedright\arraybackslash}p{0.49\textwidth}
                       >{\raggedright\arraybackslash}p{0.29\textwidth}@{}}
        \toprule
        \textbf{Strategy Field} & \textbf{Encoded Decisions} &
        \textbf{Workflow Role} \\
        \midrule
        Task profile & Design abstraction, interface, statefulness, complexity &
        Anchors strategy selection \\
        Semantic risks & Width/signedness, state/timing, protocol, storage, reset &
        Prioritizes evidence and repair \\
        Workflow family & Boolean, arithmetic, sequential, FSM, protocol, storage
        & Sets a coarse orchestration prior \\
        Verification utility & Simulation, synthesis, formal, localization,
        decomposition & Schedules tools and evidence \\
        Resource policy & Candidate, repair-round, execution, and model/EDA budgets &
        Allocates bounded execution effort \\
        Constraints & Interface invariants, tool permissions, required
        checks/evidence & Restricts admissible WorkflowSpecs \\
        \bottomrule
    \end{tabular}
    \caption{RTL Strategy Sketch fields and their workflow roles.}
    \label{tab:strategy-sketch}
\end{table*}

\section{Introduction}

Register-transfer-level (RTL) design translates architectural specifications
into cycle-accurate, synthesizable hardware descriptions and remains a
labor-intensive stage of digital integrated-circuit development. Unlike
sequential software code, RTL specifies concurrent hardware whose correctness
depends on interface conformance, width and signedness, reset behavior,
cycle-level timing, protocol compliance, and storage semantics. Recent
advances in code LLMs have made natural-language-to-RTL generation increasingly
promising~\cite{llmedasurvey}. RTL-specialized models strengthen the underlying generator through
Verilog-specific data, domain adaptation, structured reasoning, and
verification-aware post-training
\cite{verigen,rtlcoder,zhu2026qimeng}.

Model-level specialization alone, however, does not provide the execution-time
EDA evidence needed to diagnose and repair functional RTL failures.
AutoChip iteratively refines HDL using compiler and simulation
feedback~\cite{autochip}; VerilogCoder combines multi-agent Task and Circuit
Relation Graph planning with AST-based waveform tracing~\cite{verilogcoder}; and
MAGE couples multi-agent generation and debugging with high-temperature
candidate sampling and Verilog-state checkpoints~\cite{mage}. These
systems extend model generation with
planning, tool use, feedback interpretation, and iterative repair. However, their
reliability and cost also depend on the workflow used to acquire evidence and
repair failures. Boolean logic, FSMs, protocols, and storage blocks expose
different semantic objects and require different diagnostic evidence. A
mismatched workflow may therefore invoke unnecessary tools, fail to expose
decisive errors, or repeatedly repair the wrong semantic object.

We call this failure mode \emph{strategy mismatch}. It arises because a key
workflow-design problem is usually left implicit: the system must jointly
select a semantic representation, an evidence contract, a repair target, and a
resource policy, and reconsider these choices as execution evidence
accumulates. Existing workflow methods~\cite{adas,aflow,wang2026agentconductor}
primarily optimize generic agent programs or interaction structures; their
search spaces do not explicitly represent these coupled RTL-semantic choices.
We therefore define an RTL workflow strategy as a compact, task-specific
representation of which semantic risks to prioritize, what evidence to acquire,
where repairs should act, how resources should be allocated, and which workflow
family to instantiate. Unlike an executable workflow, it captures the decisions
that govern orchestration rather than a concrete sequence of agent and tool
calls. This field-intervenable abstraction enables task-specific configuration,
execution-feedback revision, and field-level credit assignment across
multi-agent RTL workflows.

We introduce RTLStrategist, a multi-agent system for module-level functional RTL generation that implements
this abstraction as a typed RTL Strategy Sketch. For each specification, a
compact Strategy Planner predicts the sketch, and a higher-capacity Workflow
Realizer instantiates it as a typed WorkflowSpec that orchestrates specialized
agents and EDA tools. Supervised fine-tuning initializes the planner, while
Group Relative Policy Optimization with Controlled Field Attribution
(GRPO-CFA)~\cite{grpo} combines group-relative sketch credit with localized
advantages derived from matched single-field executions. During
execution, EDA evidence guides
either bounded inner-loop RTL repair or outer-loop replanning
that revises the strategy and regenerates the WorkflowSpec.
To diagnose whether execution remains aligned with task-specific semantic
risks, we introduce Strategy--Evidence Alignment (SEA) diagnostics.
Risk-Aligned Solving Efficiency (RASE), reported as RASE@1M, measures
risk-aligned successful solutions per million raw model tokens, while
Risk-Targeted Revision (RTR)
diagnoses whether post-feedback edits target those risks. Our contributions are:
\begin{itemize}
    \item \textbf{Typed RTL strategy learning:} We model the coupled decision
    relation among RTL semantic risks, required EDA evidence, execution actions,
    and resource budgets as a compact, field-intervenable strategy unit, trained
    with SFT and GRPO-CFA to obtain field-localized credit while retaining
    sketch-level coherence.
    \item \textbf{Strategy-conditioned workflow synthesis:} We use a
    higher-capacity Workflow Realizer that treats workflow family as a coarse
    prior and specializes
    agent roles, diagnostic information flow, EDA-tool scheduling, repair
    policies, and resource bounds from the complete strategy.
    \item \textbf{Two-level EDA-grounded adaptation:} We separate
    bounded inner-loop RTL repair from outer-loop replanning
    that regenerates the WorkflowSpec.
    \item \textbf{SEA diagnostics and empirical evaluation:} We introduce RASE@1M
    as a token-normalized measure of risk-aligned solving efficiency and RTR as a
    secondary diagnostic of revision targeting. RTLStrategist improves
    macro-average Pass@1 by 10.16 percentage points over
    the best-performing external MAS baseline in our evaluation. On
    VerilogEval-v2-ext, it uses 60.4\% fewer raw model tokens than that baseline.
\end{itemize}

\begin{figure*}[t]
    \centering
    \includegraphics[width=0.90\textwidth]{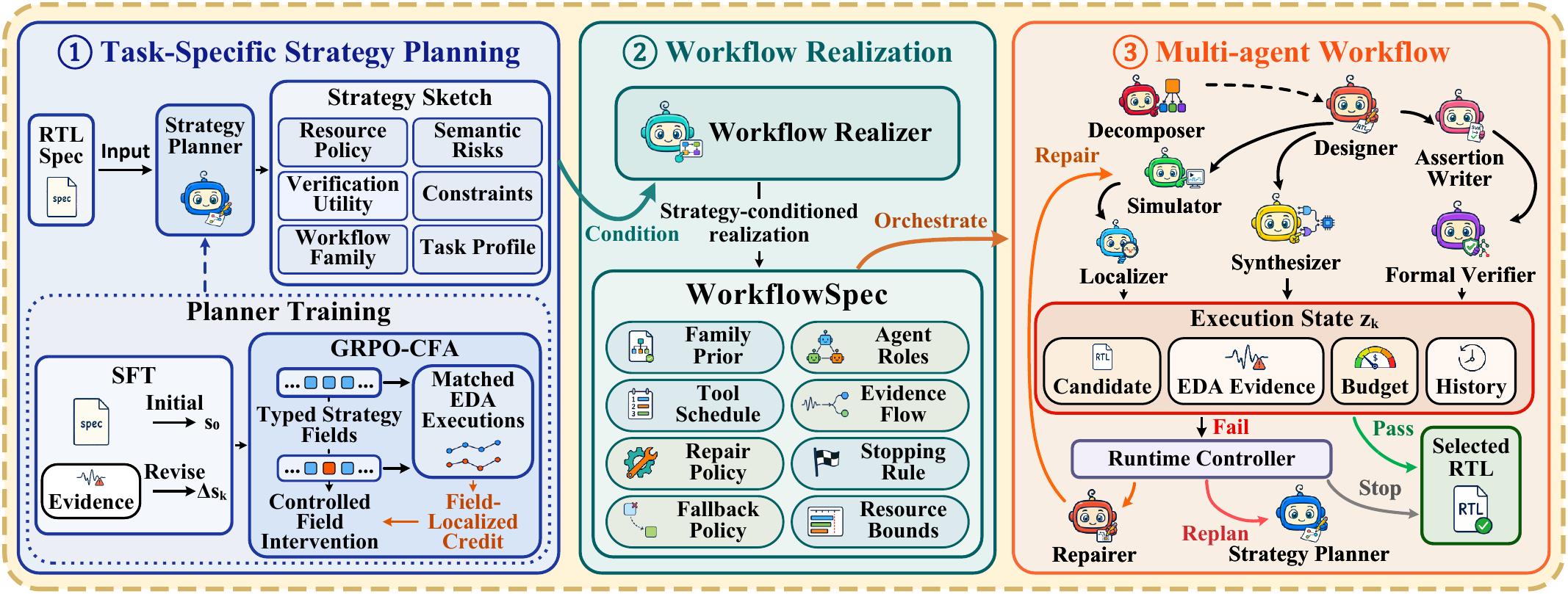}
    \caption{Overview of RTLStrategist. A trained Strategy Planner produces and
    revises an RTL Strategy Sketch, which the Workflow Realizer instantiates as
    a task-specific WorkflowSpec for agent and EDA-tool orchestration. Execution
    feedback supports inner-loop repair or outer-loop replanning. The depicted
    workflow is illustrative and varies across tasks.}
    \label{fig:system-overview}
\end{figure*}

\section{Related Work}

\subsection{RTL Generation Models and Hardware Reasoning}

RTL generation models improve Verilog competence through curated or
syntax-aware training data~\cite{verigen,rtlcoder}, controlled generation and
augmentation~\cite{betterv,origen}, and verification-aware distillation or
reinforcement learning~\cite{zhu2026qimeng,teng2025verirl}. These advances strengthen
model-level reasoning, but leave workflow selection, evidence
allocation, and post-failure control to the inference system.

\subsection{EDA-Grounded RTL Agents and Repair}

EDA-grounded agents use compiler, simulation, waveform, synthesis, and formal
feedback to repair RTL. RTLFixer and AutoChip implement feedback-driven repair
loops~\cite{rtlfixer,autochip}; VerilogCoder and MAGE add graph-based planning
or specialized multi-agent coordination~\cite{verilogcoder,mage}; and MEIC,
Veri-Sure, and HDLFORGE incorporate specialized debugging, temporal tracing,
formal verification, or model escalation~\cite{meic,verisure,hdlforge}.
These systems adapt candidates, tools, and agents during execution, but encode
adaptation in system-specific control mechanisms rather than an explicit
revisable strategy for regenerating the workflow.

\subsection{Agentic Workflow Optimization and Adaptive Orchestration}

General agentic methods optimize team composition, communication topology, or
workflow programs. DyLAN and MaAS select query-dependent teams or
architectures~\cite{dylan,maas}; Optima and AgentPrune improve collaboration
efficiency~\cite{optima,agentprune}; GPTSwarm, ADAS, and AFlow optimize
interaction graphs or agent programs~\cite{gptswarm,adas,aflow}; and
FlowReasoner, MAS-GPT, and AgentConductor learn adaptive workflow policies or
topologies~\cite{flowreasoner,ye2025masgpt,wang2026agentconductor}. Across these methods, the
optimized object remains an executable agent program, graph, or topology. Our
setting instead separates an RTL-semantic strategy from workflow realization,
allowing EDA feedback to revise semantic and orchestration decisions before
regenerating the workflow.

\section{RTLStrategist}
\label{sec:method}

RTLStrategist inserts a learned, revisable strategy layer between an RTL
specification and its multi-agent workflow. As illustrated in
Figure~\ref{fig:system-overview}, a compact Strategy Planner encodes semantic
risks, verification utility, resource policy, constraints, and workflow family
as a typed RTL Strategy Sketch. A higher-capacity Workflow Realizer maps the
sketch to a typed WorkflowSpec that governs specialized agents and EDA tools
under explicit execution constraints. We use \emph{EDA evidence} to denote
execution-derived diagnostics such as simulation traces, synthesis reports,
waveform-localization results, and formal counterexamples.

Only the Strategy Planner is trained: SFT learns schema-valid initialization
and feedback-conditioned revision, while GRPO-CFA refines field-level decisions.
At inference, an unsuccessful execution triggers either bounded inner-loop RTL
repair under the incumbent WorkflowSpec or outer-loop replanning that revises
the strategy and regenerates the workflow, separating artifact correction from
strategy adaptation.

\subsection{RTL Strategy Formulation and Feedback-Driven Adaptation}

\subsubsection{RTL Strategy and Workflow Notation}

An RTL generation instance is $x=(\ell,\iota,b)$, where $\ell$ is the natural
language specification, $\iota$ the required module interface, and $b$ an
optional public testbench. An end-to-end policy $\Pi$ produces a selected RTL
candidate $y$ and execution trace $\tau$. Functional success is
$Y(y,x)\in\{0,1\}$, and $N_{\mathrm{tok}}(\tau)$ counts raw input/output
model tokens along $\tau$. Over task distribution $\mathcal{D}$
and expected budget $B_{\mathrm{tok}}$, deployment solves
\begin{equation}
\begin{aligned}
\max_{\Pi}\quad
&\mathbb{E}_{\substack{x\sim\mathcal{D}\\
(y,\tau)\sim\Pi(\cdot\mid x)}}\!\left[Y(y,x)\right] \\
\text{s.t.}\quad
&\mathbb{E}_{\substack{x\sim\mathcal{D}\\
(y,\tau)\sim\Pi(\cdot\mid x)}}
\!\left[N_{\mathrm{tok}}(\tau)\right]\le B_{\mathrm{tok}}.
\end{aligned}
\label{eq:system-objective}
\end{equation}
Schema validity and per-run EDA limits are enforced by the runtime.

At execution round $k$, the planner outputs a typed RTL Strategy Sketch $s_k$,
which the realizer maps to a WorkflowSpec $w_k$ governing agent, tool, evidence,
repair, and stopping decisions. Table~\ref{tab:strategy-sketch} summarizes this
decision space. The workflow family is a coarse orchestration prior rather than an
exhaustive design taxonomy or fixed template; the remaining fields specialize
the realized workflow.

\subsubsection{Feedback-Driven Strategy Adaptation}

The planner first samples $s_0\sim p_{\theta}(\cdot\mid x)$, and the realizer
produces $w_0=g_{\phi}(x,s_0,\varnothing)$. The runtime executes the resulting
workflow. After execution round $k$, it records the compact state
\begin{equation}
z_k=\bigl(s_k,w_k,y_k,e_k,\mathcal{H}_k,B_k\bigr),
\label{eq:execution-state}
\end{equation}
where $y_k$ is the selected candidate, $e_k$ the EDA evidence,
$\mathcal{H}_k$ a bounded history of progress, failed checks, and attempted
actions, and $B_k$ the budget state. After an unsuccessful execution, fixed progress
and budget criteria select inner-loop repair, outer-loop replanning, or termination.
With schema-valid field update $\oplus$, revision and realization give
\begin{equation}
\begin{aligned}
\Delta s_k&\sim p_{\theta}(\cdot\mid x,s_{k-1},z_{k-1}),\\
s_k&=s_{k-1}\oplus\Delta s_k,\\
w_k&=g_{\phi}(x,s_k,z_{k-1}).
\end{aligned}
\label{eq:strategy-revision}
\end{equation}
Inner-loop repair keeps $(s_{k-1},w_{k-1})$, while termination
returns the best candidate, both under model and EDA budgets.

\subsection{Strategy Planner Training}
\label{sec:planner-training}

\subsubsection{Training Data Construction}
\label{sec:training-data}

We construct training data from a task-disjoint RTL-BenchLS pool~\cite{rtlbenchls} fixed before candidate
generation, holding out 512 SFT and 64 CFA validation tasks. For each RTL specification $x$, the teacher pipeline (\texttt{deepseek-v4-pro}) proposes
schema-valid Strategy Sketches and deterministic analyses audit hardware risks.
A Workflow Realizer and a panel of RTL workers execute the candidates in a
training-only EDA harness; correctness-first Pareto selection over execution
quality and cost yields the initial target $s_0$. For failed executions, the
panel proposes revisions from $z_k$, selected by paired gains in execution
utility. Private training references are confined to training-side auditors and verifiers;
evaluation tasks are excluded via normalized IDs, exact spec/interface fingerprints, and text-shingle similarity/containment.

The accepted initial sketches and revisions form the SFT targets. CFA
annotations are constructed separately from SFT-policy baselines through
evidence-supported, schema-preserving interventions over six strategy-field
types. Matched execution differences provide reward annotations rather than
supervised targets. The resulting SFT corpus contains 8,618 initial-strategy
targets and 4,000 feedback-conditioned revision targets. For GRPO-CFA, six
single-field interventions over 256 training specs yield 1,536
interventions; auditing retains
824 effects across 235 tasks (of 712 removed: 480 unchanged workflows, 105 infrastructure/rendering, 127 magnitude/sign; baseline pass rate 58.9\% removed vs.\ 60.0\% retained).

\subsubsection{Schema-Constrained Supervised Fine-Tuning}
\label{sec:sft}

SFT optimizes length-normalized cross-entropy over schema-valid JSON targets for
initial planning $(x,\varnothing,\varnothing)\mapsto s_0$ and
feedback-conditioned revision
$(x,s_{k-1},z_{k-1})\mapsto\Delta s_k$. The same schema validates training
targets and inference outputs. SFT therefore learns structured strategy
initialization and revision, not RTL or workflow code.

\subsubsection{GRPO with Controlled Field Attribution}
\label{sec:rl}

Whole-sketch rewards assign the same execution outcome to every strategy token.
GRPO-CFA instead uses the typed strategy fields as controlled intervention
units. For training condition $c=(x,s_{\mathrm{prev}},z)$, let $s$ be a resolved
baseline sampled from the SFT planner and
$s^{(f)}=I_f(s)$ a schema-preserving alternative that changes only an
execution-relevant field $f$. Each matched pair uses the same Realizer, EDA
configuration, failure context, budget, worker, and seed. Let $B(\tau)$ average
normalized partial progress, repair gain, and risk--evidence alignment, and
$C(\tau)$ average normalized token/EDA costs and repeated non-improving
attempts:
\begin{equation}
\resizebox{0.89\columnwidth}{!}{$U(\tau)=2Y_{\mathrm{train}}(\tau)+
\operatorname{clip}(\kappa[B(\tau)-C(\tau)],-0.75,0.75).$}
\label{eq:execution-utility}
\end{equation}
Here, $Y_{\mathrm{train}}\in\{0,1\}$ is the fixed training-harness verdict.
Clipping the auxiliary term to $[-0.75,0.75]$ ensures $U\geq1.25$ for passes and $U\leq0.75$ for failures ($\kappa=1$), so auxiliary signals cannot override correctness. With worker panel $\mathcal{W}$
and matched seeds $\mathcal{S}_w$ per worker $w$, the shared field effect is
\begin{equation}
\begin{aligned}
\bar d_{c,f,w}&=\frac{1}{|\mathcal{S}_w|}
\sum_{r\in\mathcal{S}_w}
\left[U(\tau^{(f)}_{w,r})-U(\tau_{w,r})\right],\\
\widetilde{\Delta}_{c,f}&=
\operatorname{clip}\!\left(
\frac{1}{|\mathcal{W}|}\sum_{w\in\mathcal{W}}\bar d_{c,f,w},-0.50,0.50
\right).
\end{aligned}
\label{eq:field-contrast}
\end{equation}
Only field effects supported by consistent failure-to-pass transitions or by predeclared cross-run sign-consistency and uncertainty criteria enter the reward; worker-conditioned effects remain diagnostic. Thus $\widetilde{\Delta}_{c,f}$
is a condition-specific execution contrast, not a context-independent causal
effect.

For condition $c$, the old policy samples outputs $\{o_i\}_{i=1}^{G}$, which are
resolved to complete sketches $\hat{s}_i$ by applying revision outputs to
$s_{\mathrm{prev}}$. Let $v_{i,f}$ be field $f$'s resolved value and $a_f^0$ and
$a_f^1$ the baseline and intervened values. Each schema-valid completion executes to yield trace $\tau_i$ and utility $U(\tau_i)$.
For each accepted CFA field $f$, a matched completion receives
$q_{i,f}=\widetilde{\Delta}_{c,f}[\mathbf{1}(v_{i,f}=a_f^1)-
\mathbf{1}(v_{i,f}=a_f^0)]$, which enters only $A_{i,f}^{\mathrm{F}}$ and never $R_i^{\mathrm{G}}$:
\begin{equation}
\begin{aligned}
R_i^{\mathrm{G}}&=\begin{cases}
\lambda_{\mathrm{schema}}+U(\tau_i),&S_i=1,\\
r_{\mathrm{invalid}},&S_i=0,
\end{cases}\\
A_i^{\mathrm{G}}&=\operatorname{GN}_{j}(R_j^{\mathrm{G}})_i,\quad
A_{i,f}^{\mathrm{F}}=\operatorname{GN}_{j\in\mathcal{M}_f}(q_{j,f})_i.
\end{aligned}
\label{eq:hierarchical-advantages}
\end{equation}
Here $S_i\in\{0,1\}$ indicates schema validity, $\lambda_{\mathrm{schema}}=0.02$, $r_{\mathrm{invalid}}=-1.20$ is the
invalid-output reward floor, $\operatorname{GN}$ denotes group normalization,
and $\mathcal{M}_f$ contains completions selecting $a_f^0$ or $a_f^1$. Invalid
or unmatched outputs receive no field credit; non-varying field rewards yield
$A_{i,f}^{\mathrm{F}}=0$.

For field-value token span $\mathcal{T}_{i,f}$, GRPO-CFA routes field and global
credit as
\begin{equation}
A_{i,u}=\begin{cases}
(1-\eta)A_{i,f}^{\mathrm{F}}+\eta A_i^{\mathrm{G}},
&u\in\mathcal{T}_{i,f},\ i\in\mathcal{M}_f,\\
\eta A_i^{\mathrm{G}}, &\text{otherwise}.
\end{cases}
\label{eq:token-advantage}
\end{equation}
The coefficient $\eta=0.05$ retains weaker sketch-level credit for structural
coherence. Only online completions enter clipped GRPO ($\epsilon=0.20$, KL $\beta=0.03$);
controlled alternatives remain reward annotations.

\subsection{Strategy-Conditioned Workflow Realization}
\label{sec:realization}

A Strategy Sketch specifies \emph{what} workflow-level decisions should be made
while abstracting away their concrete orchestration. Given the RTL specification
$x$, current strategy $s_k$, and preceding execution state $z_{k-1}$ (empty at
initialization), the Workflow Realizer synthesizes the typed WorkflowSpec $w_k$
in Equation~\ref{eq:strategy-revision}. This hierarchy keeps the learned strategy
compact and revisable while realizing structured task-specific agent and EDA-tool
composition, rather than picking a fixed
template or generating unconstrained code.

The complete Strategy Sketch conditions realization. Workflow family provides
a coarse prior over agent roles and information flow; risks and verification
utilities determine participating agents, evidence dependencies, tool schedules,
and repair targets; and resource and constraint policies bound candidate
allocation, repair rounds, interfaces, stopping, and fallback. Available roles
cover RTL design and repair, task decomposition, assertion construction, and
evidence localization, while approved EDA interfaces expose simulation,
synthesis, waveform analysis, and bounded formal checking. Tasks in the same
family can therefore realize different agent compositions, diagnostic flows,
and repair policies.

The resulting WorkflowSpec serves as a typed execution contract over agent
dependencies, diagnostic information flow, repair, and termination. A deterministic validator
checks schema consistency, tool permissions, evidence dependencies, and resource
bounds, after which a deterministic renderer produces a constrained runtime
procedure over approved interfaces. Inner-loop repair preserves this contract,
whereas outer-loop replanning invokes the realizer to produce a replacement
WorkflowSpec, connecting learned decisions to constrained EDA execution and
two-level adaptation.

\subsection{EDA-Grounded Two-Level Adaptation}
\label{sec:execution}

Each WorkflowSpec executes a family-conditioned diagnostic schedule while the
runtime enforces the public interface and clock/reset contract. Simulation,
waveform localization, synthesis, and bounded formal analysis provide functional,
localization, structural, and temporal evidence, respectively. After failure,
the runtime updates the compact state $z_k$ in
Equation~\ref{eq:execution-state}, which the controller uses for adaptation and
exposes to the planner during outer-loop replanning.

\begin{figure}[t]
    \centering
    \includegraphics[width=0.88\columnwidth]{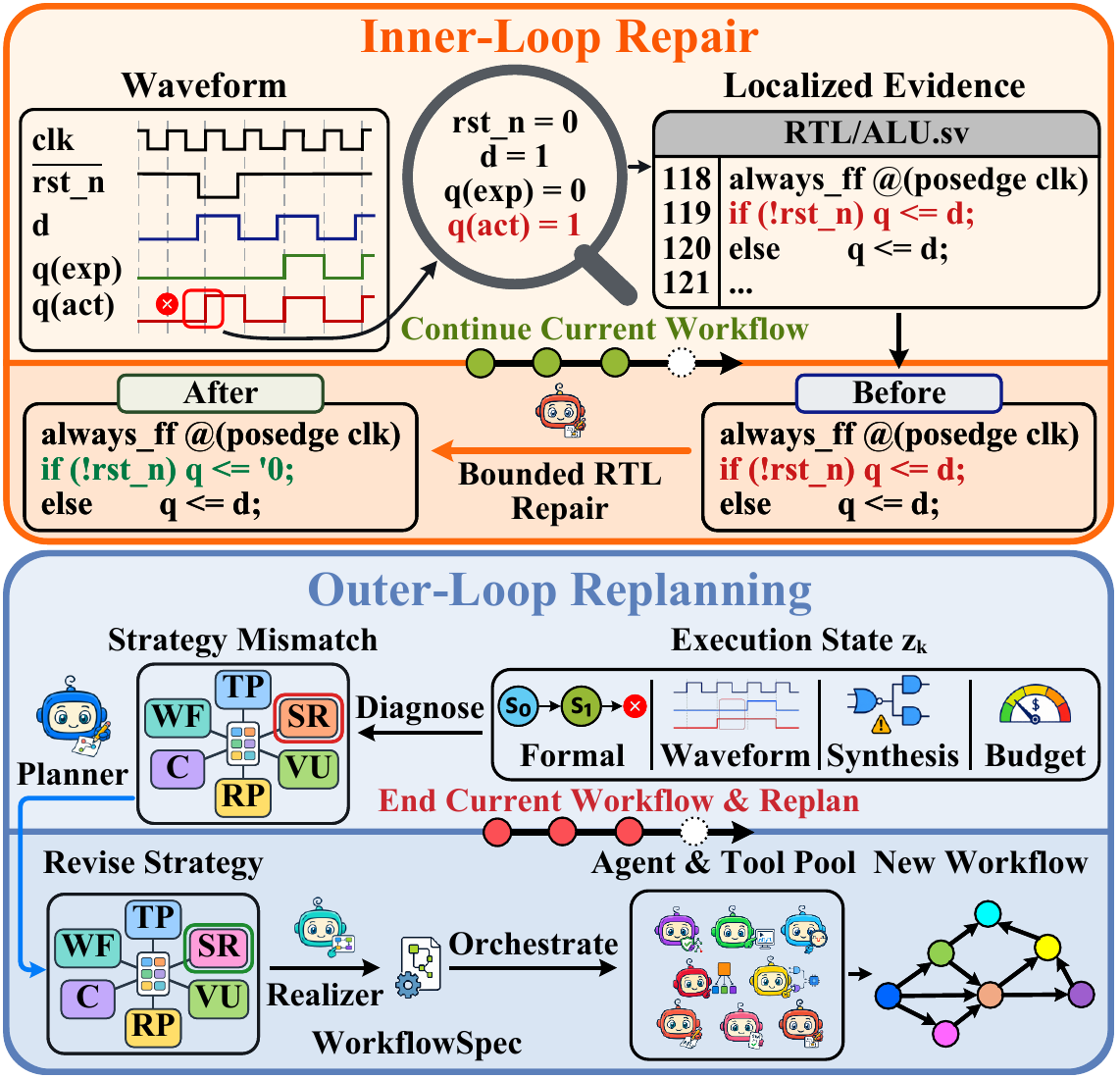}
    \caption{EDA-grounded two-level adaptation. Inner-loop repair updates RTL
    under the incumbent WorkflowSpec; outer-loop replanning revises the strategy
    and realizes a replacement WorkflowSpec for re-execution.}
    \label{fig:repair-replan}
\end{figure}

As illustrated in Figure~\ref{fig:repair-replan}, inner-loop repair uses localized EDA evidence and the declared semantic target
to edit RTL under the incumbent WorkflowSpec. After a failed execution, the controller continues \textsc{repair} when the
current workflow yields actionable, target-localized evidence and recent
repairs improve the incumbent candidate. It selects \textsc{replan} when the
evidence remains non-diagnostic or repair progress stagnates and sufficient
budget remains; otherwise, it selects \textsc{stop} to return the best
candidate. Replanning
occurs only between complete workflow executions, with schema and budget checks
applied to each replacement.

\begin{table*}[t]
\centering
\small
\setlength{\tabcolsep}{7pt}
\begin{tabular}{@{}lcccc@{}}
\toprule
\textbf{Method} &
\textbf{VerilogEval-v2-ext} &
\textbf{RTLLM-v2} &
\textbf{CVDP cid003} &
\textbf{Macro Avg.} \\
\midrule
\multicolumn{5}{@{}l}{\textbf{\textit{Direct RTL generation}}} \\
GPT-4o mini & \mstd{47.85}{0.48} & \mstd{42.00}{2.00} &
\mstd{19.23}{1.28} & \mstd{36.36}{0.81} \\
Gemini 3 Pro & \mstd{79.90}{0.48} & \mstd{62.67}{3.06} &
\mstd{33.33}{1.28} & \mstd{58.63}{1.19} \\
\midrule
\multicolumn{5}{@{}l}{\textbf{\textit{Single-agent systems}}} \\
AutoChip (w.\ GPT-4o mini) & \mstd{48.80}{0.48} & \mstd{48.00}{2.00} &
\mstd{24.36}{2.56} & \mstd{40.39}{1.18} \\
AutoChip (w.\ Gemini 3 Pro) & \mstd{80.38}{1.44} & \mstd{64.00}{4.00} &
\mstd{46.58}{3.23} & \mstd{63.65}{0.75} \\
\midrule
\multicolumn{5}{@{}l}{\textbf{\textit{Multi-agent systems}}} \\
ChipMATE-Agents-9B & \mstd{67.94}{0.96} & \mstd{72.00}{2.00} &
\mstd{41.03}{3.85} & \mstd{60.32}{1.49} \\
VerilogCoder (w.\ Gemini 3 Pro) & \mstd{82.62}{1.68} & \mstd{70.67}{3.06} &
\mstd{39.74}{1.28} & \mstd{64.34}{1.79} \\
MAGE (w.\ Gemini 3 Pro) & \mstd{86.12}{0.48} & \mstd{80.00}{2.00} &
\ustd{51.28}{2.56} & \mstd{72.47}{0.62} \\
Veri-Sure (w.\ Gemini 3 Pro) & \ustd{90.91}{0.96} & \ustd{82.67}{2.31} &
\mstd{48.29}{1.48} & \ustd{73.96}{1.42} \\
RTLStrategist (w.\ GPT-4o mini) & \mstd{62.68}{0.96} &
\mstd{58.00}{4.00} & \mstd{32.05}{1.28} & \mstd{50.91}{1.43} \\
RTLStrategist (w.\ Gemini 3 Pro) & \bmstd{94.58}{1.00} &
\bmstd{90.67}{1.15} & \bmstd{67.09}{3.23} & \bmstd{84.11}{1.15} \\
\bottomrule
\end{tabular}
\caption{Pass@1 (\%) across three RTL benchmarks and their macro average.
Results are reported as mean $\pm$ std over 3 runs.}
\label{tab:main-results}
\end{table*}

\begin{table}[t]
\centering
\small
\setlength{\tabcolsep}{2pt}
\begin{tabular*}{\columnwidth}{@{\extracolsep{\fill}}lccccc@{}}
\toprule
\multirow{2}{*}{\textbf{Method}} &
\multirow{2}{*}{\textbf{P@1} $\uparrow$} &
\multicolumn{3}{c}{\textbf{Model Tokens (k/task)} $\downarrow$} &
\multirow{2}{*}{\textbf{RASE@1M} $\uparrow$} \\
\cmidrule(lr){3-5}
& & \textbf{In} & \textbf{Out} & \textbf{Total} & \\
\midrule
AutoChip & 80.38 & \underline{16.3} & \textbf{6.9} & \underline{23.1} &
7.80 \\
VerilogCoder & 82.62 & 168.8 & 85.8 & 254.6 & 2.37 \\
MAGE & 86.12 & 16.8 & 19.7 & 36.5 & \underline{12.15} \\
Veri-Sure & \underline{90.91} & 34.4 & 19.1 & 53.5 & 7.79 \\
RTLStrategist & \textbf{94.58} & \textbf{5.7} & \underline{15.5} &
\textbf{21.2} & \textbf{33.43} \\
\bottomrule
\end{tabular*}
\caption{Correctness and model-side token efficiency on VerilogEval-v2-ext
(3 runs). Token counts average raw per-task model tokens (all stages,
rounded independently); RASE@1M gives risk-aligned successes per 1M tokens.}
\label{tab:v2ext-efficiency}
\end{table}

\subsection{Strategy--Evidence Alignment Diagnostics}
\label{sec:sea}

Official evaluation measures functional success but not whether evidence and
subsequent repair target task-relevant hardware risks. We therefore introduce
Strategy--Evidence Alignment (SEA), which measures alignment among task risks,
acquired EDA evidence, and repair targets using method-independent annotations
and mappings fixed before comparison. Before execution, each task receives a risk vector
$r_t\in[0,1]^K$ from public metadata, interfaces, family annotations, and manual
audit. Each evidence event $e_j$ maps to $v_j\in[0,1]^K$ with reliability
$\rho_j\in[0,1]$; accumulated evidence uses diminishing returns:
\begin{equation}
a_{m,t,k}=1-\prod_{e_j\in E_{m,t}}(1-\rho_jv_{j,k}).
\label{eq:evidence-aggregation}
\end{equation}
Let $c_{m,t}$ denote coverage of required risks and $p_{m,t}$ precision against
irrelevant evidence (with stabilizer $\varepsilon_0=10^{-8}$):
\begin{equation}
c_{m,t}=\frac{r_t^\top a_{m,t}}{\lVert r_t\rVert_1+\varepsilon_0},\quad
p_{m,t}=\frac{r_t^\top a_{m,t}}{\lVert a_{m,t}\rVert_1+\varepsilon_0}.
\label{eq:coverage-precision}
\end{equation}
Their harmonic mean defines the alignment score $\alpha_{m,t}$:
\begin{equation}
\alpha_{m,t}=
\frac{2c_{m,t}p_{m,t}}{c_{m,t}+p_{m,t}+\varepsilon_0}.
\label{eq:alignment}
\end{equation}
Let $s_{m,t}=Y_{m,t}\cdot\alpha_{m,t}$ denote risk-aligned success. To avoid
comparison-dependent anchors, RASE@1M macro-averages
risk-aligned successes per million raw model tokens across workflow
families:
\begin{equation}
\mathrm{RASE@1M}_{m}=\frac{1}{|\mathcal{F}|}
\sum_{f\in\mathcal{F}}
\frac{\sum_{t\in\mathcal{T}_f}s_{m,t}}
    {\sum_{t\in\mathcal{T}_f}N_{m,t}/N_0}.
\label{eq:rase}
\end{equation}
$N_{m,t}$ counts all raw input and output model tokens consumed on task $t$, including
planning, realization, generation, repair, selection, and replanning. $\mathcal{F}$ is the family set, $\mathcal{T}_f$ its task subset, and
$N_0=10^6$ sets the scale. RASE@1M is an unbounded
rate combining success, alignment, and token use, complementing
Pass@1 and token results.

Risk-Targeted Revision (RTR) measures whether an RTL edit after failed execution
$q\in S_{m,t}$ targets the diagnosed risk. For $g_q,u_q\in[0,1]^K$,
\begin{equation}
\mathrm{RTR}_q=
\frac{2\lVert\min(g_q,u_q)\rVert_1}
{\lVert g_q\rVert_1+\lVert u_q\rVert_1+\varepsilon_0},
\quad q\in S_{m,t}.
\label{eq:rtr}
\end{equation}
Here, $g_q$ encodes the diagnosed risks and $u_q$ is inferred from the subsequent
RTL edit using a shared diff-to-risk mapping; if no edit follows,
$u_q=\mathbf{0}$. The minimum is elementwise. RTR averages failures within each
task and then macro-averages tasks with at least one failure; it is undefined
when no revision opportunity exists.

\section{Experiments}
\label{sec:experiments}

\subsection{Experimental Setup}

\paragraph{Benchmarks and metrics.}
We evaluate VerilogEval-v2-ext (209 tasks)~\cite{verilogeval,verisure},
RTLLM-v2 (50 tasks)~\cite{rtllm,openllmrtl}, and the CVDP specification-to-RTL subset (cid003, 78 tasks)~\cite{cvdp}. These suites span distinct scales and task compositions, testing whether correctness
and efficiency gains persist beyond any single RTL benchmark family. Pass@1 is
the fraction of tasks whose returned terminal RTL
candidate passes the official evaluator; we report its mean and sample standard
deviation over three runs. Macro Avg. is the unweighted mean of the three
benchmark Pass@1 values per run; means and deltas are computed before rounding. We also
report per-task raw input, output, and total model tokens together with RASE@1M;
RTR supports controlled ablations and revision-level analysis.

\paragraph{Training and implementation.}
The Strategy Planner, initialized from Qwen2.5-Coder-3B-Instruct~\cite{qwen25coder}, is
the only trained component, trained with two SFT epochs ($\approx$790
steps) and 500 GRPO-CFA steps ($G=16$). In
each configuration, the backbone in Table~\ref{tab:main-results} serves as the Workflow Realizer and replaceable
agent roles (temperature $0.2$). CFA field effects are estimated across two local workers
(ChipMATE-V-9B and Qwen2.5-Coder-14B-Instruct). At inference,
runtime tiers initialize unset resource fields to 1/2/4 candidates (up to 6 on high-risk tasks),
1--4 realized inner-loop repair rounds (schema range 0--8), and one outer-loop replanning round.

\paragraph{Baselines.}
We reproduce MAGE~\cite{mage}, Veri-Sure~\cite{verisure},
VerilogCoder~\cite{verilogcoder}, AutoChip~\cite{autochip}, and
ChipMATE~\cite{chipmate} using the recommended configuration in each paper or
released implementation. Their returned RTL is assessed by the same official
evaluator, with model-token use recorded by a common accountant. AutoChip
provides the single-agent baseline with iteration-count parameter $n=10$.
``w.\ Model'' means that the named backbone fills all replaceable model-driven
roles. Internal ablations hold backbone, runtime, tools, and budgets fixed.

\subsection{Main Results}

\paragraph{Correctness and backbone transfer.}
Table~\ref{tab:main-results} separates direct generation, simulator-guided
single-agent repair, and multi-agent execution. RTLStrategist leads all three
benchmarks with an 84.11\% macro average. It exceeds Veri-Sure, the
best-performing external MAS baseline in our evaluation, by 10.16 points, and
MAGE, the best-performing peer-reviewed MAS baseline, by 11.64 points. Under
matched backbones, it exceeds
AutoChip by 10.52 macro points with GPT-4o mini and 20.46 with Gemini 3 Pro.
On CVDP, RTLStrategist reaches 67.09\%, 20.51 points above AutoChip with the
same Gemini backbone. This contrast supports task-adaptive workflows
over agentic feedback alone.

\paragraph{Evidence-efficient RTL solving.}

\begin{figure*}[t]
    \centering
    \begin{minipage}[b]{0.47\textwidth}
        \centering
        \includegraphics[width=0.80\linewidth]{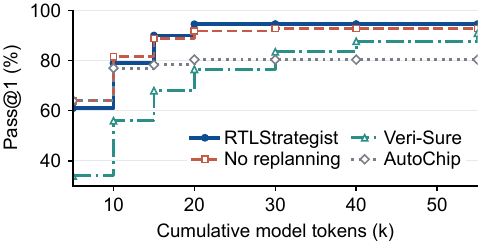}\par
        {\small\textbf{(a) Anytime performance}}
    \end{minipage}\hfill
    \begin{minipage}[b]{0.47\textwidth}
        \centering
        \includegraphics[width=0.80\linewidth]{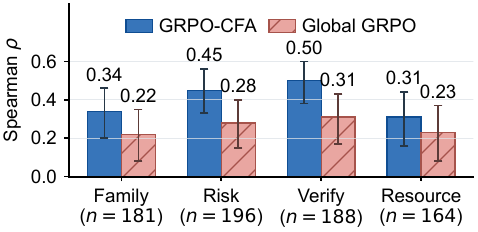}\par
        {\small\textbf{(b) Field-effect alignment}}
    \end{minipage}
    \caption{Anytime performance and field-credit alignment on VerilogEval-v2-ext. (a)~Trace-based Pass@1 under per-task token cutoffs. (b)~Spearman $\rho$ between held-out field effects and preference margins (95\% bootstrap CIs; $n$ valid pairs of 209).}
    \label{fig:mechanistic-analysis}
\end{figure*}

Table~\ref{tab:v2ext-efficiency} shows that on VerilogEval-v2-ext,
RTLStrategist reaches 94.58\% Pass@1 with 21.2k model tokens per task. It
improves over Veri-Sure by 3.67 points with 60.4\% fewer
tokens, and over MAGE by 8.46 points with 41.9\% fewer tokens. It also attains
the highest RASE@1M (33.43 versus 12.15 for the best-performing baseline on this metric). Because RASE is composite, this gap reflects the combination of
functional success, risk--evidence alignment, and raw-token efficiency rather
than an independent correctness gain.

Figure~\ref{fig:mechanistic-analysis}(a) presents a trace-based anytime profile,
obtained by truncating each recorded execution trace at cumulative raw
model-token cutoffs and applying the native candidate selector to the candidates
available by each cutoff. The variant without outer-loop replanning performs
slightly better at the lowest cutoffs, whereas RTLStrategist overtakes it near
15k tokens and reaches 94.58\% after that variant saturates at 92.82\%.
AutoChip plateaus earlier, while Veri-Sure improves more gradually. This
crossover is consistent with replanning becoming useful after repair under the
incumbent workflow begins to saturate.

\subsection{Ablation Studies}

We isolate strategy learning, explicit strategy representation, task-specific
workflow realization, and outer-loop replanning under the same backbone,
evaluator, tools, and budgets. \emph{w/o Planner Training} uses the base
Strategy Planner with the same prompt and schema constraints but no parameter
updates. \emph{w/o GRPO-CFA} uses SFT alone, whereas \emph{w/o CFA} retains
global GRPO without field-localized credit.
\emph{w/o Strategy Sketch} uses the same Realizer to generate WorkflowSpecs directly and revise them from execution feedback, and \emph{w/o Adaptive Workflow}
uses one predeclared workflow contract for every task. \emph{w/o Replanning}
disables the outer adaptation loop. Table~\ref{tab:ablation} reports Pass@1,
RASE@1M, and RTR.

\begin{table}[tb]
\centering
\small
\setlength{\tabcolsep}{1.8pt}
\begin{tabular}{@{}lcccccc@{}}
\toprule
\multirow{2}{*}{\textbf{Variant}} &
\multicolumn{3}{c}{\textbf{VerilogEval-v2-ext}} &
\multicolumn{3}{c}{\textbf{RTLLM-v2}} \\
\cmidrule(lr){2-4}\cmidrule(lr){5-7}
& \textbf{P@1} & \textbf{RASE} & \textbf{RTR} &
\textbf{P@1} & \textbf{RASE} & \textbf{RTR} \\
\midrule
w/o Planner Training & 83.6 & 9.9 & 0.12 & 74.7 & 8.6 & 0.13 \\
w/o GRPO-CFA & 88.4 & 23.8 & 0.21 & 78.0 & 20.6 & 0.19 \\
w/o CFA & 93.3 & 28.9 & 0.33 & 88.0 & 29.5 & 0.32 \\
w/o Strategy Sketch & 84.7 & 17.8 & 0.24 & 78.7 & 14.4 & 0.26 \\
w/o Adaptive Workflow & 88.5 & 23.4 & 0.25 & 78.0 & 19.4 & 0.24 \\
w/o Replanning & 92.8 & 32.2 & 0.34 & 82.7 & 29.3 & 0.30 \\
\midrule
\textbf{RTLStrategist} & \textbf{94.6} & \textbf{33.4} & \textbf{0.38} &
\textbf{90.7} & \textbf{33.4} & \textbf{0.35} \\
\bottomrule
\end{tabular}
\caption{Component ablations on VerilogEval-v2-ext and RTLLM-v2 (3 runs;
higher is better).}
\label{tab:ablation}
\end{table}

\begin{table}[t]
\centering
\small
\setlength{\tabcolsep}{2.5pt}
\begin{tabular*}{\columnwidth}{@{\extracolsep{\fill}}lcc@{}}
\toprule
\textbf{(a) Representation control} & \textbf{VerilogEval-v2-ext} & \textbf{RTLLM-v2} \\
\midrule
\hspace{6pt}Direct WorkflowSpec & 81.50 & 79.33 \\
\hspace{6pt}Generic typed plan & 85.17 & 80.00 \\
\hspace{6pt}\textbf{RTL Strategy Sketch} & \textbf{93.30} & \textbf{88.67} \\
\midrule
\textbf{(b) Continuation control} & \textbf{Pass@1} & \textbf{$\Delta$} \\
\midrule
\hspace{6pt}Restart & 25.0 & $-$15.0 \\
\hspace{6pt}Repair & 29.0 & $-$11.0 \\
\hspace{6pt}\textbf{Replan+continue} & \textbf{40.0} & -- \\
\bottomrule
\end{tabular*}
\caption{Controlled studies (Pass@1 \%). (a)~Matched 3B Planners (deepseek-v4.1-flash-1017, 3-run mean). (b)~100 frozen failures under equal budgets (incl.\ Planner/Realizer).}
\label{tab:controlled-studies}
\end{table}

The ablations separate the effects of strategy learning from workflow
realization. Removing Planner training produces the largest overall
degradation, while global GRPO and field-localized CFA provide successive gains.
Crucially, allowing the same Realizer to generate WorkflowSpecs directly and revise them from execution feedback, without an explicit Strategy Sketch, reduces Pass@1 by
9.9 points on VerilogEval-v2-ext and 12.0 points on RTLLM-v2. Since the Realizer,
tools, and budgets remain unchanged, this result isolates the benefit of the
learned intermediate strategy from Realizer capacity alone. In a training-matched three-arm control (Table~\ref{tab:controlled-studies}a), equally trained 3B Planners outputting the RTL Strategy Sketch outperform a format- and field-matched generic typed plan without RTL risk/family labels by 8.13 and 8.67 points, and direct WorkflowSpecs by 11.80 and 9.34 points.
Using a single predeclared workflow also degrades both benchmarks, while outer-loop replanning contributes 1.8 and 8.0 points. Under equal remaining budgets from 100 frozen failure states (Table~\ref{tab:controlled-studies}b), \emph{Replan+continue} solves 11 more cases than continued repair and 15 more than restarting.

Figure~\ref{fig:mechanistic-analysis}(b) provides field-level evidence by
correlating matched execution contrasts with planner preference margins.
GRPO-CFA reaches within-field Spearman correlations of 0.31--0.50, compared
with 0.22--0.31 for global GRPO, with larger gains for semantic-risk and
verification-action fields. This supports the value of field-localized credit.

\section{Conclusion}

In summary, RTLStrategist addresses strategy mismatch in EDA-grounded RTL
generation by treating workflow design as a task-specific, revisable strategy
rather than a fixed execution scaffold. A compact Strategy Planner trained with
SFT and GRPO-CFA learns typed workflow decisions, while a higher-capacity
Workflow Realizer instantiates them as constrained multi-agent EDA workflows
that support inner-loop RTL repair and outer-loop replanning. Across
three RTL benchmarks, RTLStrategist achieves 84.11\% macro-average Pass@1,
outperforming the best-performing external MAS baseline in our evaluation by
10.16 percentage points; on VerilogEval-v2-ext, it reaches 94.58\% Pass@1 while
using 60.4\% fewer raw model tokens. These results advance EDA-grounded RTL
generation toward workflows that adapt to task semantics and execution evidence.
Evaluation remains limited to module-level functional correctness
within the current typed strategy vocabulary; extending RTLStrategist to
compositional designs and PPA-aware objectives is an important direction for
future work.

\section*{Acknowledgments}
This work was supported in part by the Natural Science Foundation of Shanghai under Grant 25ZR1401198, and in part by the National Natural Science Foundation of China under Grant U22A2050 and Grant 62432009.

{\sloppy
\bibliography{references}

@article{verigen,
  title={VeriGen: A Large Language Model for Verilog Code Generation},
  author={Thakur, Shailja and Ahmad, Baleegh and Pearce, Hammond and Tan, Benjamin and Dolan-Gavitt, Brendan and Karri, Ramesh and Garg, Siddharth},
  journal={ACM Transactions on Design Automation of Electronic Systems},
  volume={29},
  number={3},
  pages={1--31},
  year={2024},
  doi={10.1145/3643681},
  publisher={ACM}
}

@article{rtlcoder,
  title={{RTLCoder}: Fully Open-Source and Efficient {LLM}-Assisted {RTL} Code Generation Technique},
  author={Liu, Shang and Fang, Wenji and Lu, Yao and Wang, Jing and Zhang, Qijun and Zhang, Hongce and Xie, Zhiyao},
  journal={IEEE Transactions on Computer-Aided Design of Integrated Circuits and Systems},
  volume={44},
  number={4},
  pages={1448--1461},
  year={2025},
  doi={10.1109/TCAD.2024.3483089},
  publisher={IEEE}
}

@misc{autochip,
  title={{AutoChip}: Automating {HDL} Generation Using {LLM} Feedback},
  author={Thakur, Shailja and Blocklove, Jason and Pearce, Hammond and Tan, Benjamin and Garg, Siddharth and Karri, Ramesh},
  year={2024},
  eprint={2311.04887},
  archivePrefix={arXiv},
  primaryClass={cs.PL}
}

@inproceedings{verilogcoder,
  title={{VerilogCoder}: Autonomous Verilog Coding Agents with Graph-based Planning and Abstract Syntax Tree ({AST})-based Waveform Tracing Tool},
  author={Ho, Chia-Tung and Ren, Haoxing and Khailany, Brucek},
  booktitle={Proceedings of the AAAI Conference on Artificial Intelligence},
  volume={39},
  pages={300--307},
  year={2025}
}

@inproceedings{mage,
  title={{MAGE}: A Multi-Agent Engine for Automated {RTL} Code Generation},
  author={Zhao, Yujie and Zhang, Hejia and Huang, Hanxian and Yu, Zhongming and Zhao, Jishen},
  booktitle={2025 62nd ACM/IEEE Design Automation Conference (DAC)},
  pages={1--7},
  year={2025},
  doi={10.1109/DAC63849.2025.11133191}
}

@misc{verisure,
  title={{Veri-Sure}: A Contract-Aware Multi-Agent Framework with Temporal Tracing and Formal Verification for Correct {RTL} Code Generation},
  author={Liu, Jiale and Zhou, Taiyu and Jiang, Tianqi},
  year={2026},
  eprint={2601.19747},
  archivePrefix={arXiv},
  primaryClass={cs.AR}
}

@inproceedings{verilogeval,
  title={{VerilogEval}: Evaluating Large Language Models for Verilog Code Generation},
  author={Liu, Mingjie and Pinckney, Nathaniel and Khailany, Brucek and Ren, Haoxing},
  booktitle={2023 IEEE/ACM International Conference on Computer-Aided Design},
  pages={1--8},
  year={2023},
  organization={IEEE}
}

@inproceedings{rtllm,
  title={{RTLLM}: An Open-Source Benchmark for Design {RTL} Generation with Large Language Model},
  author={Lu, Yao and Liu, Shang and Zhang, Qijun and Xie, Zhiyao},
  booktitle={2024 29th Asia and South Pacific Design Automation Conference},
  pages={722--727},
  year={2024},
  organization={IEEE}
}

@misc{cvdp,
  title={Comprehensive Verilog Design Problems: A Next-Generation Benchmark Dataset for Evaluating Large Language Models and Agents on {RTL} Design and Verification},
  author={Pinckney, Nathaniel and Deng, Chenhui and Ho, Chia-Tung and Tsai, Yun-Da and Liu, Mingjie and Zhou, Wenfei and Khailany, Brucek and Ren, Haoxing},
  year={2025},
  eprint={2506.14074},
  archivePrefix={arXiv},
  primaryClass={cs.AR}
}

@article{zhu2026qimeng,
  title={{QiMeng-CodeV-R1}: Reasoning-Enhanced {Verilog} Generation},
  author={Zhu, Yaoyu and Huang, Di and Lyu, Hanqi and Zhang, Xiaoyun and Li, Chongxiao and Shi, Wenxuan and Wu, Yutong and Mu, Jianan and Wang, Jinghua and Zhao, Yang and Jin, Pengwei and Cheng, Shuyao and Liang, Shengwen and Zhang, Xishan and Zhang, Rui and Du, Zidong and Guo, Qi and Hu, Xing and Chen, Yunji},
  journal={Advances in Neural Information Processing Systems},
  volume={38},
  pages={154266--154300},
  year={2026}
}

@inproceedings{teng2025verirl,
  title={{VERIRL}: Boosting the {LLM}-Based Verilog Code Generation via Reinforcement Learning},
  author={Teng, Fu and Pan, Miao and Zhang, Xuhong and He, Zhezhi and Yang, Yiyao and Chai, Xinyi and Qi, Mengnan and Lu, Liqiang and Yin, Jianwei},
  booktitle={2025 IEEE/ACM International Conference on Computer-Aided Design (ICCAD)},
  pages={1--9},
  year={2025},
  organization={IEEE}
}

@misc{rtlbenchls,
  title={{RTL-BenchLS}: A Large-Scale Benchmark for {RTL} Reasoning and Generation with Large Language Models},
  author={Wang, Jing and Liu, Shang and Fang, Wenji and Wu, Yuchao and Zhu, Yugao and Xie, Zhiyao},
  year={2026},
  eprint={2606.08976},
  archivePrefix={arXiv},
  primaryClass={cs.AI}
}

@misc{hdlforge,
  title={{HDLFORGE}: A Two-Stage Multi-Agent Framework for Efficient Verilog Code Generation with Adaptive Model Escalation},
  author={Abdollahi, Armin and Shokoufa, Saeid and Ashrafi, Negin and Kamal, Mehdi and Pedram, Massoud},
  year={2026},
  eprint={2603.04646},
  archivePrefix={arXiv},
  primaryClass={cs.AR}
}

@inproceedings{adas,
  title={Automated Design of Agentic Systems},
  author={Hu, Shengran and Lu, Cong and Clune, Jeff},
  booktitle={International Conference on Learning Representations},
  pages={21344--21377},
  year={2025}
}

@inproceedings{aflow,
  title={{AFlow}: Automating Agentic Workflow Generation},
  author={Zhang, Jiayi and Xiang, Jinyu and Yu, Zhaoyang and Teng, Fengwei and Chen, Xionghui and Chen, Jiaqi and Zhuge, Mingchen and Cheng, Xin and Hong, Sirui and Wang, Jinlin and Zheng, Bingnan and Liu, Bang and Luo, Yuyu and Wu, Chenglin},
  booktitle={International Conference on Learning Representations},
  pages={34040--34077},
  year={2025}
}

@inproceedings{maas,
  title={Multi-agent Architecture Search via Agentic Supernet},
  author={Zhang, Guibin and Niu, Luyang and Fang, Junfeng and Wang, Kun and Bai, Lei and Wang, Xiang},
  booktitle={Proceedings of the International Conference on Machine Learning},
  pages={75834--75852},
  year={2025}
}

@inproceedings{
ye2025masgpt,
title={{MAS}-{GPT}: Training {LLM}s to Build {LLM}-based Multi-Agent Systems},
author={Rui Ye and Shuo Tang and Rui Ge and Yaxin Du and Zhenfei Yin and Siheng Chen and Jing Shao},
booktitle={Proceedings of the International Conference on Machine Learning},
year={2025},
url={https://openreview.net/forum?id=3CiSpY3QdZ}
}

@inproceedings{gptswarm,
  title={{GPTSwarm}: Language Agents as Optimizable Graphs},
  author={Zhuge, Mingchen and Wang, Wenyi and Kirsch, Louis and Faccio, Francesco and Khizbullin, Dmitrii and Schmidhuber, J{\"u}rgen},
  booktitle={Proceedings of the International Conference on Machine Learning},
  pages={62743--62767},
  year={2024}
}

@misc{flowreasoner,
  title={{FlowReasoner}: Reinforcing Query-Level Meta-Agents},
  author={Gao, Hongcheng and Liu, Yue and He, Yufei and Dou, Longxu and Du, Chao and Deng, Zhijie and Hooi, Bryan and Lin, Min and Pang, Tianyu},
  year={2025},
  eprint={2504.15257},
  archivePrefix={arXiv},
  primaryClass={cs.AI}
}

@inproceedings{wang2026agentconductor,
  title={{AgentConductor}: Topology Evolution for Multi-Agent Competition-Level Code Generation},
  author={Wang, Siyu and Lu, Ruotian and Yang, Zhihao and Wang, Yuchao and Zhang, Yanzhou and Xu, Lei and Xu, Qimin and Yin, Guojun and Chen, Cailian and Guan, Xinping},
  booktitle={Proceedings of the International Conference on Machine Learning},
  year={2026}
}

@misc{grpo,
  title={DeepSeekMath: Pushing the Limits of Mathematical Reasoning in Open Language Models},
  author={Shao, Zhihong and Wang, Peiyi and Zhu, Qihao and Xu, Runxin and Song, Junxiao and Bi, Xiao and Zhang, Haowei and Zhang, Mingchuan and Li, Y. K. and Wu, Y. and Guo, Daya},
  year={2024},
  eprint={2402.03300},
  archivePrefix={arXiv},
  primaryClass={cs.CL}
}

@misc{chipmate,
  title={{ChipMATE}: Multi-Agent Training via Reinforcement Learning for Enhanced {RTL} Generation},
  author={Yu, Zhongkai and Lin, Yichen and Zhou, Chenyang and Zhang, Yuwei and Zhou, Kun and Cui, Junxia and Ye, Haotian and Hu, Zhengding and Pan, Zaifeng and Wang, Ruiyi and Zhao, Yujie and Zhang, Hejia and Shang, Jingbo and Zhao, Jishen and Ding, Yufei},
  year={2026},
  eprint={2605.12857},
  archivePrefix={arXiv},
  primaryClass={cs.AR}
}

@article{llmedasurvey,
  title={A Survey of Research in Large Language Models for Electronic Design Automation},
  author={Pan, Jingyu and Zhou, Guanglei and Chang, Chen-Chia and Jacobson, Isaac and Hu, Jiang and Chen, Yiran},
  journal={ACM Transactions on Design Automation of Electronic Systems},
  volume={30},
  number={3},
  pages={1--21},
  year={2025},
  doi={10.1145/3715324},
  publisher={ACM}
}

@inproceedings{betterv,
  title={{BetterV}: Controlled Verilog Generation with Discriminative Guidance},
  author={Pei, Zehua and Zhen, Huiling and Yuan, Mingxuan and Huang, Yu and Yu, Bei},
  booktitle={Proceedings of the 41st International Conference on Machine Learning},
  series={Proceedings of Machine Learning Research},
  volume={235},
  pages={40145--40153},
  year={2024}
}

@inproceedings{origen,
  title={{OriGen}: Enhancing {RTL} Code Generation with Code-to-Code Augmentation and Self-Reflection},
  author={Cui, Fan and Yin, Chenyang and Zhou, Kexing and Xiao, Youwei and Sun, Guangyu and Xu, Qiang and Guo, Qipeng and Liang, Yun and Zhang, Xingcheng and Song, Demin and Lin, Dahua},
  booktitle={Proceedings of the 43rd IEEE/ACM International Conference on Computer-Aided Design},
  pages={1--9},
  year={2024},
  doi={10.1145/3676536.3676830},
  publisher={ACM}
}

@inproceedings{rtlfixer,
  title={{RTLFixer}: Automatically Fixing {RTL} Syntax Errors with Large Language Model},
  author={Tsai, Yunda and Liu, Mingjie and Ren, Haoxing},
  booktitle={Proceedings of the 61st ACM/IEEE Design Automation Conference},
  pages={1--6},
  year={2024},
  doi={10.1145/3649329.3657353},
  publisher={ACM}
}

@inproceedings{meic,
  title={{MEIC}: Re-thinking {RTL} Debug Automation Using {LLMs}},
  author={Xu, Ke and Sun, Jialin and Hu, Yuchen and Fang, Xinwei and Shan, Weiwei and Wang, Xi and Jiang, Zhe},
  booktitle={Proceedings of the 43rd IEEE/ACM International Conference on Computer-Aided Design},
  pages={1--9},
  year={2024},
  doi={10.1145/3676536.3676801},
  publisher={ACM}
}

@inproceedings{openllmrtl,
  title={{OpenLLM-RTL}: Open Dataset and Benchmark for {LLM}-Aided Design {RTL} Generation},
  author={Liu, Shang and Lu, Yao and Fang, Wenji and Li, Mengming and Xie, Zhiyao},
  booktitle={Proceedings of the 43rd IEEE/ACM International Conference on Computer-Aided Design},
  pages={1--9},
  year={2024},
  doi={10.1145/3676536.3697118},
  publisher={ACM}
}

@inproceedings{dylan,
  title={A Dynamic {LLM}-Powered Agent Network for Task-Oriented Agent Collaboration},
  author={Liu, Zijun and Zhang, Yanzhe and Li, Peng and Liu, Yang and Yang, Diyi},
  booktitle={First Conference on Language Modeling},
  year={2024}
}

@inproceedings{optima,
  title={{Optima}: Optimizing Effectiveness and Efficiency for {LLM}-Based Multi-Agent System},
  author={Chen, Weize and Yuan, Jiarui and Qian, Chen and Yang, Cheng and Liu, Zhiyuan and Sun, Maosong},
  booktitle={Findings of the Association for Computational Linguistics: ACL 2025},
  pages={11534--11557},
  year={2025},
  doi={10.18653/v1/2025.findings-acl.601},
  publisher={Association for Computational Linguistics}
}

@inproceedings{agentprune,
  title={Cut the Crap: An Economical Communication Pipeline for {LLM}-Based Multi-Agent Systems},
  author={Zhang, Guibin and Yue, Yanwei and Li, Zhixun and Yun, Sukwon and Wan, Guancheng and Wang, Kun and Cheng, Dawei and Yu, Jeffrey Xu and Chen, Tianlong},
  booktitle={International Conference on Learning Representations},
  pages={75389--75428},
  year={2025}
}

@misc{qwen25coder,
  title={{Qwen2.5-Coder} Technical Report},
  author={Hui, Binyuan and Yang, Jian and Cui, Zeyu and Yang, Jiaxi and Liu, Dayiheng and Zhang, Lei and Liu, Tianyu and Zhang, Jiajun and Yu, Bowen and Lu, Keming and Dang, Kai and Fan, Yang and Zhang, Yichang and Yang, An and Men, Rui and Huang, Fei and Zheng, Bo and Miao, Yibo and Quan, Shanghaoran and Feng, Yunlong and Ren, Xingzhang and Ren, Xuancheng and Zhou, Jingren and Lin, Junyang},
  year={2024},
  eprint={2409.12186},
  archivePrefix={arXiv},
  primaryClass={cs.CL}
}

@inproceedings{lora,
  title={{LoRA}: Low-Rank Adaptation of Large Language Models},
  author={Hu, Edward J. and Shen, Yelong and Wallis, Phillip and Allen-Zhu, Zeyuan and Li, Yuanzhi and Wang, Shean and Wang, Lu and Chen, Weizhu},
  booktitle={International Conference on Learning Representations},
  year={2022}
}

@inproceedings{pytorch,
  title={{PyTorch}: An Imperative Style, High-Performance Deep Learning Library},
  author={Paszke, Adam and Gross, Sam and Massa, Francisco and Lerer, Adam and Bradbury, James and Chanan, Gregory and Killeen, Trevor and Lin, Zeming and Gimelshein, Natalia and Antiga, Luca and Desmaison, Alban and K{\"o}pf, Andreas and Yang, Edward and DeVito, Zachary and Raison, Martin and Tejani, Alykhan and Chilamkurthy, Sasank and Steiner, Benoit and Fang, Lu and Bai, Junjie and Chintala, Soumith},
  booktitle={Advances in Neural Information Processing Systems},
  volume={32},
  year={2019}
}

@inproceedings{transformers,
  title={Transformers: State-of-the-Art Natural Language Processing},
  author={Wolf, Thomas and Debut, Lysandre and Sanh, Victor and Chaumond, Julien and Delangue, Clement and Moi, Anthony and Cistac, Pierric and Rault, Tim and Louf, R{\'e}mi and Funtowicz, Morgan and Davison, Joe and Shleifer, Sam and von Platen, Patrick and Ma, Clara and Jernite, Yacine and Plu, Julien and Xu, Canwen and Le Scao, Teven and Gugger, Sylvain and Drame, Mariama and Lhoest, Quentin and Rush, Alexander M.},
  booktitle={Proceedings of the 2020 Conference on Empirical Methods in Natural Language Processing ({EMNLP}): System Demonstrations},
  pages={38--45},
  year={2020},
  publisher={Association for Computational Linguistics},
  doi={10.18653/v1/2020.emnlp-demos.6}
}

@inproceedings{vllm,
  title={Efficient Memory Management for Large Language Model Serving with {PagedAttention}},
  author={Kwon, Woosuk and Li, Zhuohan and Zhuang, Siyuan and Sheng, Ying and Zheng, Lianmin and Yu, Cody Hao and Gonzalez, Joseph E. and Zhang, Hao and Stoica, Ion},
  booktitle={Proceedings of the 29th Symposium on Operating Systems Principles},
  pages={611--626},
  year={2023},
  publisher={ACM},
  doi={10.1145/3600006.3613165}
}

@misc{iverilog,
  title={Icarus Verilog},
  author={Williams, Stephen and contributors},
  howpublished={\url{https://steveicarus.github.io/iverilog/}},
  year={2026}
}

@misc{verilator,
  title={Verilator Documentation},
  author={Snyder, Wilson and contributors},
  howpublished={\url{https://verilator.org/guide/latest/}},
  year={2026}
}

@inproceedings{yosys,
  title={{Yosys} Open Synthesis Suite},
  author={Wolf, Clifford},
  booktitle={Proceedings of the 21st Austrian Workshop on Microelectronics},
  year={2013}
}

@misc{symbiyosys,
  title={{SymbiYosys} Documentation},
  author={{YosysHQ}},
  howpublished={\url{https://symbiyosys.readthedocs.io/}},
  year={2026}
}

@inproceedings{z3,
  title={{Z3}: An Efficient {SMT} Solver},
  author={de Moura, Leonardo and Bj{\o}rner, Nikolaj},
  booktitle={Tools and Algorithms for the Construction and Analysis of Systems},
  pages={337--340},
  year={2008},
  publisher={Springer},
  doi={10.1007/978-3-540-78800-3_24}
}
}

\clearpage
\twocolumn[
\begin{center}
    {\LARGE\bfseries Appendix\par}
    \vspace{0.6em}
\end{center}
]
\appendix
\setcounter{figure}{0}
\setcounter{table}{0}
\setcounter{equation}{0}
\renewcommand{\thefigure}{S\arabic{figure}}
\renewcommand{\thetable}{S\arabic{table}}
\renewcommand{\theequation}{S\arabic{equation}}
\emergencystretch=1em

\section{Supplementary Experimental Setup}

This section complements the experimental protocol in the main paper. We first
specify how external
systems and internal controls are instantiated, and then provide the training,
execution, and data-construction details needed to interpret and reproduce the
reported results. Unless stated otherwise, all benchmark scores use the official evaluator on the
terminal candidate returned by each system. Reference RTL source code and
official adjudication scripts are never exposed to generation, repair, planning, or
candidate selection; when a benchmark includes a public testbench (e.g.,
VerilogEval-v2-ext), feedback-driven methods obtain only black-box simulation
diagnostics from the EDA toolchain. The implementation settings and expanded
mathematical definitions below document the exact experimental configurations.

\subsection{Baseline Details}

We organize comparison methods into direct generation, single-agent feedback,
and multi-agent RTL generation. This grouping distinguishes improvements due
to iterative EDA feedback from those due to multi-agent orchestration. For each
external agentic baseline, we preserve the method-defining orchestration,
candidate-selection rule, stopping condition, and tool-use policy from its
paper or released implementation. When the system exposes a replaceable
model-driven role, we substitute the backbone named in the result table; fixed
components and method-specific control logic are left unchanged.

For AutoChip~\cite{autochip}, we retain its native compiler- and
simulation-feedback loop and set $n=10$, the default and largest feedback
budget evaluated in the original study and the setting associated with its
best reported overall result.

Consequently, the external comparison preserves each baseline's native
inference protocol rather than imposing RTLStrategist's internal resource
allocation on it.

All methods are evaluated on the same task instances with the corresponding
official benchmark harness. We evaluate only the terminal RTL returned by each
method and record every input and output token consumed by its model-driven
components with a common accountant. These choices align the correctness and
token measurements while retaining the behavior that defines each baseline.

\subsection{Internal Ablation Controls}

The internal ablations compare learning, representation, realization, and
online adaptation while holding the Gemini 3 Pro backbone, official evaluator,
approved EDA interfaces, launch defaults, budget schema, runtime checks, and
final-candidate selector fixed. Realized allocations may still differ with the
strategy produced by each variant. The controls otherwise differ only in the
component named by the ablation:

\begin{itemize}
    \item \emph{w/o Planner Training} replaces the trained Planner with its
    untrained Qwen2.5-Coder-3B-Instruct initialization~\cite{qwen25coder} while retaining the
    same prompt, output schema,
    validator, and downstream realization procedure. This control tests whether
    constrained prompting alone accounts for the learned planning behavior.
    \item \emph{w/o GRPO-CFA} stops training after SFT. It therefore preserves
    schema learning and feedback-conditioned revision examples but removes all
    execution-derived policy optimization.
    \item \emph{w/o CFA} performs global GRPO with the same rollout conditions,
    whole-sketch execution utility, and optimization schedule. It removes the
    field-local term and assigns the global advantage to every output token.
    Comparing it with the full method measures the observed contribution of
    field-localized credit rather than GRPO itself.
    \item \emph{w/o Strategy Sketch} removes the learned intermediate
    representation. The same Realizer directly generates a WorkflowSpec from
    the task and, after feedback, revises that WorkflowSpec from the execution
    state. Realizer capacity, runtime validation, tools, budgeting interface,
    and controller constraints remain unchanged.
    \item \emph{w/o Adaptive Workflow} retains the Planner and its typed sketch
    but restricts the Realizer to a single fixed orchestration contract for all
    tasks. Risk, evidence, and resource values may parameterize this contract,
    but its roles, dependency structure, and coarse tool schedule are shared.
    \item \emph{w/o Replanning} retains the initial task-adaptive sketch,
    realized WorkflowSpec, and bounded inner-loop repair. It disables only the
    outer-loop strategy update and WorkflowSpec regeneration after a failed
    execution.
\end{itemize}

Together, the first three controls distinguish schema-constrained initialization,
execution-level reinforcement learning, and CFA; the remaining controls test
the explicit strategy layer, task-specific realization, and feedback-driven
strategy revision, respectively.

\subsection{Implementation and Training Details}
\label{app:training}

\paragraph{Compute and software environment.}
Experiments run on Ubuntu 20.04.6 LTS (Linux 5.15.0-139, x86-64) with two Intel
Xeon Silver 4310 processors (24 physical cores and 48 threads in total) and
four NVIDIA A800 80GB PCIe GPUs. SFT uses all four GPUs, whereas GRPO-CFA uses
one. The optimization stack comprises Python 3.11.15, PyTorch 2.5.1+cu124~\cite{pytorch},
CUDA 12.4, cuDNN 9.1.0, NVIDIA driver 550.127.08, Transformers 4.57.6~\cite{transformers}, TRL
0.15.2, Accelerate 1.13.0, PEFT 0.13.0, and Datasets 4.8.5.
Local serving for the 3B Strategy Planner uses Transformers/PEFT with JSON-schema-constrained decoding via \texttt{lm-format-enforcer} behind a local FastAPI endpoint, while local CFA worker inference uses vLLM~\cite{vllm} (0.7.2 for Qwen2.5-Coder-14B-Instruct and 0.19.1 for ChipMATE-V-9B); closed-source frontier backbones (Gemini 3 Pro, GPT-4o mini, and \texttt{deepseek-v4.1-flash-1017}) serve as the Workflow Realizer and replaceable agent roles via API.

The EDA stack comprises Icarus Verilog and VVP 10.3~\cite{iverilog} for compilation and
simulation, Verilator 5.026~\cite{verilator}, Yosys 0.44~\cite{yosys} for synthesis,
and SymbiYosys 0.66~\cite{symbiyosys} with 64-bit Z3 4.8.7~\cite{z3} for bounded formal checking. Tool
versions and interfaces are fixed across the main method and all internal
controls.

\paragraph{Model assignment.}
The Strategy Planner is initialized from
Qwen2.5-Coder-3B-Instruct~\cite{qwen25coder} and is the only component updated
by SFT and GRPO-CFA. It emits a complete initial Strategy Sketch or a sparse
feedback-conditioned update, rather than RTL or executable workflow code. In
all formal evaluation runs, this trained checkpoint is the sole Strategy
Planner; teacher models are used only for training-data construction. In
each end-to-end configuration, the backbone named in the main result table
serves as the Workflow Realizer and all replaceable model-driven agent roles.

\paragraph{Two-stage Planner optimization.}
SFT learns both full initial sketches and sparse feedback-conditioned updates
under the production JSON schema. GRPO-CFA then initializes from the SFT
adapter and optimizes the same Planner using execution-derived field effects.
Table~\ref{tab:training-hyperparameters} reports the stage-specific training
configuration; values not applicable to a stage are marked with an en dash.

\begin{table*}[t]
    \centering
    \small
    \setlength{\tabcolsep}{6pt}
    \renewcommand{\arraystretch}{1.12}
    \begin{tabular}{@{}>{\raggedright\arraybackslash}p{0.24\textwidth}
                       >{\raggedright\arraybackslash}p{0.34\textwidth}
                       >{\raggedright\arraybackslash}p{0.34\textwidth}@{}}
        \toprule
        \textbf{Setting} &
        \textbf{SFT} &
        \textbf{GRPO-CFA} \\
        \midrule
        Initialization
        & Qwen2.5-Coder-3B-Instruct
        & SFT adapter \\
        Parameterization
        & LoRA rank 32, scale 64, dropout $0.05$~\cite{lora}
        & Continued adapter optimization \\
        Duration
        & 2 epochs ($\approx$790 steps)
        & 500 steps \\
        Optimizer
        & AdamW; zero weight decay
        & AdamW; zero weight decay \\
        Learning-rate schedule
        & $1\times10^{-4}$; linear
        & $7.5\times10^{-7}$; constant with warmup \\
        Warmup ratio
        & $0.03$
        & $0.10$ \\
        Batch or group size
        & 32 effective (1/device, 8 accumulation steps, 4 GPUs)
        & $G=16$ completions per condition (1 condition/step, 1 GPU) \\
        Configured token limits
        & 4,096 tokens
        & 3,072-token prompt; 768-token completion \\
        Sampling
        & --
        & Temperature $1.0$; top-$p=0.97$ \\
        Maximum gradient norm
        & $1.0$
        & $0.1$ \\
        Random seed
        & 42
        & 53 \\
        \bottomrule
    \end{tabular}
    \caption{Training configuration for the two-stage Strategy Planner
    optimization.}
    \label{tab:training-hyperparameters}
\end{table*}

The token limits in Table~\ref{tab:training-hyperparameters} apply only to the
Planner interface. The 768-token GRPO-CFA completion contains a compact typed
sketch or sparse update, while the 3,072-token prompt contains the specification
and normalized bounded state rather than raw execution traces. SFT uses BF16
arithmetic and gradient checkpointing.

\paragraph{GRPO-CFA objective settings.}
GRPO-CFA extends group relative policy optimization (GRPO)~\cite{grpo} with
field-localized execution credit. It uses KL coefficient $\beta=0.03$, likelihood-ratio clipping
$\epsilon=0.20$, schema reward $\lambda_{\mathrm{schema}}=0.02$, and
field/global mixing coefficient $\eta=0.05$. Invalid completions receive a
reward floor of $-1.20$. Retained field effects must meet the $0.01$ magnitude
threshold described in Appendix~\ref{app:data}; their values are clipped to
$[-0.50,0.50]$. Controlled
alternatives supply reward annotations only. All policy-gradient updates are
computed from online Planner completions, so intervened sketches are not
treated as supervised targets or policy samples.

CFA field effects are estimated with two local RTL workers,
ChipMATE-V-9B~\cite{chipmate} and Qwen2.5-Coder-14B-Instruct~\cite{qwen25coder}.
Using two workers reduces dependence on a single
RTL generator when determining whether a field intervention has a consistent
execution effect. Realizer and worker calls use temperature $0.2$. Across all
internal variants, the schema normalizer, deterministic renderer, runtime
controller, approved EDA interfaces, and candidate-selection logic remain
fixed.

\paragraph{Inference controls.}
Candidate and repair allocations are governed by the trained Planner's validated
Strategy Sketch, conditioned on task difficulty and semantic risks. Runtime tiers
provide default candidate initializations of 1/2/4 for SIMPLE/STANDARD/COMPLEX,
which the Planner may increase up to 6 on high-risk COMPLEX tasks via the
resource policy. Realized inner-loop repair allowances are 1--2, 2--4, and 3--4
rounds for the three tiers, respectively, within the 0--8 schema range, and
outer-loop replanning is limited to one round. The three repeated evaluation
runs use seeds 42, 43, and 44, and the CVDP harness uses fixed seed 75031.
Schema validation, interface enforcement, EDA
permissions, and final-candidate selection remain fixed across internal
variants.

\paragraph{Runtime normalization.}
In implementation, the six canonical workflow families map one-to-one to
internal schema identifiers (e.g., \texttt{boolean\_truth\_table} for Boolean and
\texttt{fsm\_state\_table} for FSM). Before execution, the normalizer checks schema conformance, referential
integrity, tool permissions, evidence dependencies, and resource consistency;
the deterministic renderer then converts a valid WorkflowSpec into a
constrained Python procedure executed inside a \texttt{RestrictedPython}
sandbox bound to approved agent and EDA interfaces. Under the formal evaluation
contract, invalid Realizer outputs trigger up to two validation-feedback
retries (three attempts total) before invoking a conservative sketch-derived
fallback marked in the trace, while the fixed controller---not the
Planner---selects repair, replanning, or termination.

\paragraph{Controller and candidate-selection rules.}
The Planner predicts or updates strategy fields only; a fixed deterministic
controller governs inner-loop repair, outer-loop replanning, and termination.
Simulation and waveform-localization diagnostics guide inner-loop RTL repair,
and an edit is retained when it resolves reported errors or achieves a
non-decreasing public simulation score. When failures remain unresolved under
the incumbent workflow and remaining budget permits, the controller triggers
outer-loop replanning; repeat-failure checks suppress redundant retries, and
strictly improved candidates replace the incumbent. Final candidate selection
ranks candidates by internal public verification outcomes first and execution
cost second, without access to reference RTL or final adjudication verdicts.
Because Table~\ref{tab:v2ext-efficiency} in the main paper accounts for all Planner, Realizer,
generation, repair, selection, and replanning tokens, model-side token
accounting remains comprehensive across all stages. For Gemini 3 Pro in Table~\ref{tab:v2ext-efficiency}
of the main paper, model-side output token counts include reasoning tokens,
while RTLStrategist passes compact bounded states rather than raw logs across
rounds, yielding a lower input-to-output token ratio.

\subsection{Complete GRPO-CFA Optimization Objective}

The equations below give the complete training objective used for Planner
training; the main paper presents its compact form.
Writing the benefit and cost averages in full, the fixed execution utility is
\begin{equation}
\begin{aligned}
U(\tau)&=2Y_{\mathrm{train}}(\tau)\\
&\quad+\operatorname{clip}\!\Bigl(
\tfrac{1}{3}\bigl[P(\tau)+G_{\mathrm{repair}}(\tau)
+A_{\mathrm{risk}}(\tau)\bigr]\\
&\qquad-\tfrac{1}{3}\bigl[C_{\mathrm{tok}}(\tau)+C_{\mathrm{EDA}}(\tau)
+C_{\mathrm{stall}}(\tau)\bigr],\\
&\qquad-0.75,0.75\Bigr).
\end{aligned}
\label{eq:execution-utility-expanded}
\end{equation}
$Y_{\mathrm{train}}\in\{0,1\}$ is the fixed training-harness verdict. Public
test progress $P$, repair gain $G_{\mathrm{repair}}$, and risk--evidence
alignment $A_{\mathrm{risk}}$ are normalized benefit terms.
$C_{\mathrm{tok}}$, $C_{\mathrm{EDA}}$, and $C_{\mathrm{stall}}$ are the
corresponding normalized token-cost, EDA-cost, and repeated-non-improvement
terms. All six auxiliary terms lie in $[0,1]$. This is the $\kappa=1$ expansion
of Equation~(\ref{eq:execution-utility}) in the main paper. Specifically,
$C_{\mathrm{tok}}=\min(1,N_{\mathrm{tok}}/10^4)$,
$C_{\mathrm{EDA}}=\min(1,N_{\mathrm{EDA}}/10)$, and
$C_{\mathrm{stall}}=\min(1,N_{\mathrm{stall}})$, where $N_{\mathrm{tok}}$,
$N_{\mathrm{EDA}}$, and $N_{\mathrm{stall}}$ denote raw model tokens, EDA
calls, and non-improving repair attempts; one-shot passes requiring no repair
round have $G_{\mathrm{repair}}=0$. Because the auxiliary difference is clipped to
$[-0.75,0.75]$, a passing execution has utility at least $1.25$, whereas a
failing execution has utility at most $0.75$; auxiliary progress or efficiency
therefore cannot reverse the correctness ordering.

We now complete the optimization objective summarized in the main paper. For a
condition $c$, GRPO samples a group
$\{o_i\}_{i=1}^{G}\sim p_{\theta_{\mathrm{old}}}(\cdot\mid c)$ and avoids a
learned value critic by normalizing rewards within that group~\cite{grpo}. Each
schema-valid online completion is resolved, realized, and executed to obtain
$\tau_i$, giving
\begin{equation}
\begin{aligned}
R_i^{G}&=\begin{cases}
\lambda_{\mathrm{schema}}+U(\tau_i),&S_i=1,\\
r_{\mathrm{invalid}},&S_i=0,
\end{cases}\\
A_i^{G}&=\operatorname{GN}_{j\in\{1,\ldots,G\}}(R_j^{G})_i.
\end{aligned}
\label{eq:appendix-global-reward}
\end{equation}
For a field $f$ with an accepted CFA effect, let
$\mathcal M_f$ contain the online completions whose resolved value equals the
baseline or intervened value and define
$A_{i,f}^{F}=\operatorname{GN}_{j\in\mathcal M_f}(q_{j,f})_i$ for
$i\in\mathcal M_f$; otherwise the field-local term is unavailable. The
signed CFA reward $q_{i,f}$ is used only here and never enters
$R_i^{G}$. The
advantage routed to output token $u$ is
\begin{equation}
A_{i,u}=\begin{cases}
(1-\eta)A_{i,f}^{F}+\eta A_i^{G},
&u\in\mathcal T_{i,f},\ i\in\mathcal M_f,\\
\eta A_i^{G}, & \text{otherwise}.
\end{cases}
\label{eq:appendix-token-advantage}
\end{equation}
Here, $\mathcal T_{i,f}$ is the field-value token span in completion $i$.
This is the token-routing rule stated in the main paper.
$\operatorname{GN}$ denotes normalization over the explicitly supplied index
set $\mathcal I$:
\begin{equation}
\begin{aligned}
\operatorname{GN}_{j\in\mathcal I}(x_j)_i&=
\frac{x_i-\mu_x}{\sigma_x+\delta},\qquad
\mu_x=\frac{1}{|\mathcal I|}\sum_{j\in\mathcal I}x_j,\\
\sigma_x&=\sqrt{\frac{1}{|\mathcal I|}
\sum_{j\in\mathcal I}(x_j-\mu_x)^2},
\end{aligned}
\end{equation}
where the fixed $\delta>0$ only prevents division by zero. If a field does not
vary within $\mathcal M_f$, its field advantage is set to zero. The global-GRPO
control removes $A_{i,f}^{F}$ and assigns the whole-sketch advantage
$A_{i,u}=A_i^{G}$ uniformly to all tokens.

For token $u$ of completion $o_i$, define the policy ratio
\begin{equation}
\rho_{i,u}(\theta)=
\frac{p_{\theta}(o_{i,u}\mid c,o_{i,<u})}
{p_{\theta_{\mathrm{old}}}(o_{i,u}\mid c,o_{i,<u})}
\end{equation}
and its clipped surrogate
\begin{equation}
\begin{aligned}
\ell_{i,u}(\theta)=\min\bigl\{
&\rho_{i,u}(\theta)A_{i,u},\\
&\operatorname{clip}(\rho_{i,u}(\theta),1-\epsilon,1+\epsilon)A_{i,u}
\bigr\}.
\end{aligned}
\end{equation}
We use the nonnegative per-token KL estimator from GRPO,
\begin{equation}
d^{\mathrm{KL}}_{i,u}=
\frac{p_{\mathrm{ref}}(o_{i,u}\mid c,o_{i,<u})}
{p_{\theta}(o_{i,u}\mid c,o_{i,<u})}
-\log\!\frac{p_{\mathrm{ref}}(o_{i,u}\mid c,o_{i,<u})}
{p_{\theta}(o_{i,u}\mid c,o_{i,<u})}-1.
\end{equation}
The minimized Planner loss is
\begin{equation}
\begin{aligned}
\mathcal{L}_{\mathrm{GRPO\text{-}CFA}}
={}&-\mathbb{E}_{c,\{o_i\}\sim p_{\theta_{\mathrm{old}}}}\!\Biggl[
\frac{1}{G}\sum_{i=1}^{G}\frac{1}{|o_i|}\\
&\qquad\times\sum_{u=1}^{|o_i|}\left(\ell_{i,u}(\theta)
-\beta d^{\mathrm{KL}}_{i,u}\right)\Biggr].
\end{aligned}
\label{eq:grpo-cfa-loss}
\end{equation}
Thus GRPO supplies group-relative, clipped policy optimization and reference
regularization, while CFA changes only how execution credit is assigned to
tokens. Controlled alternatives determine $q_{i,f}$ but never enter the
sampling expectation or likelihood ratio.

\subsection{Planner Data Construction and Quality Filtering}
\label{app:data}

We construct the training pool from RTL-BenchLS tasks~\cite{rtlbenchls} and partition it by task
before any teacher call, workflow execution, or controlled intervention. To
prevent train--test contamination against VerilogEval-v2-ext, RTLLM-v2, and
CVDP, evaluation tasks are excluded using three checks: normalized task
identifiers, exact specification and interface fingerprints, and text-shingle
similarity/containment. Thus, records derived from the
same RTL task cannot cross training and validation boundaries. The 512-task SFT
validation partition is disjoint from all SFT targets, and the 64-task CFA
validation partition is disjoint from the 256 specifications used to construct
CFA rewards.

For SFT target construction, a teacher pipeline (teacher model
\texttt{deepseek-v4-pro}) proposes initial sketches and feedback-conditioned
sparse revisions. Deterministic
analyzers independently audit interface, timing, reset, width, protocol, and
storage risks. Every proposal must parse under the production schema,
normalize successfully, and satisfy cross-field constraints before it can be
executed. The surviving proposals are realized and evaluated in the fixed
training harness; correctness-first Pareto filtering over execution quality and
cost, followed by deterministic tie-breaking, selects 8,618 initial-strategy
targets and 4,000 revision targets. A held-out sample from the SFT validation
partition is manually audited for workflow-family choice, semantic-risk
coverage, verification utility, and consistency between the observed failure
and the proposed revision.

For CFA annotation construction, baseline sketches are sampled from the SFT
Planner after invalid and duplicate outputs are removed. For each of the 256
CFA training specifications, we construct one evidence-supported,
schema-preserving alternative for each of six schema fields aligned one-to-one
with the paper-level Strategy Field types: \texttt{task\_profile},
\texttt{semantic\_risks}, \texttt{workflow\_family},
\texttt{verification\_utility}, \texttt{resource\_policy}, and
\texttt{constraints}. Each alternative changes only the selected field and
keeps the other five fixed. This produces 1,536
task--field interventions. Within a matched pair, the Realizer, EDA stack,
failure context, execution budget, worker, and run condition are identical;
only the selected field changes. Running each of two local workers in three
matched execution runs produces 9,216 matched run pairs. We first average the
three run-level
contrasts within each worker and then average the two worker-level estimates to
obtain the shared field effect.

We retain an attribution when its absolute shared effect is at least $0.01$
and at least five of the six worker--run contrasts agree in sign, or when the
intervention produces a stable failure-to-pass transition (at least five of the
six matched worker--run pairs). This audit retains
824 effects spanning 235 tasks. Rejected or ambiguous effects may be inspected
for diagnostics but never contribute to the training reward.
Table~\ref{tab:cfa-filtering-breakdown} summarizes the 712 interventions
removed from the 1,536 task--field attempts (824 retained, 53.6\%). Most
removals (67.4\%) occur when the field perturbation produces no change in the
realized workflow and therefore supplies no execution contrast for attribution.
Removed and retained interventions exhibit nearly identical baseline pass rates
(58.9\% vs.\ 60.0\%) and run-to-run variation (0.11 vs.\ 0.12), indicating
that filtering removes non-contrastive or noisy pairs rather than harder tasks.

\begin{table}[t]
    \centering
    \small
    \setlength{\tabcolsep}{6pt}
    \begin{tabular}{@{}lcc@{}}
        \toprule
        \textbf{Removal Reason} & \textbf{Count ($n$)} & \textbf{Share} \\
        \midrule
        Workflow unchanged & 480 & 67.4\% \\
        Infrastructure/rendering & 105 & 14.7\% \\
        Magnitude/sign criteria & 127 & 17.8\% \\
        \midrule
        \textbf{Total removed} & \textbf{712} & \textbf{100.0\%} \\
        \bottomrule
    \end{tabular}
    \caption{Breakdown of the 712 CFA interventions removed during attribution
    filtering out of 1,536 task--field attempts (824 retained across 235 tasks;
    shares may not sum to 100.0\% due to rounding).}
    \label{tab:cfa-filtering-breakdown}
\end{table}

Final-evaluation specifications, official adjudication scripts, reference RTL,
official test verdicts, and evaluation traces never enter SFT or GRPO-CFA
construction. Private references associated with the training pool are visible
only to training-side auditors and verifiers, never to the Planner input or the
model-driven RTL worker. Intervention-derived rewards use only the fixed
training harness and training-partition artifacts. For every accepted record,
we retain its source partition, task identifier, teacher version, normalized
target, and execution provenance so that the target-selection and attribution
decisions remain traceable.

\subsection{Prompt Templates}
\label{app:prompt-templates}

Following the reproducibility practice of exposing structured orchestration
interfaces in agentic systems~\cite{wang2026agentconductor,verisure}, we provide the
three prompts that define the boundary between strategy
prediction, feedback-conditioned revision, and workflow realization. The
templates retain every decision-bearing instruction while abbreviating only
the closed-vocabulary values and the mechanical JSON syntax enforced by the
production response schema.
Worker-agent prompts are role-specific specializations of the realized
contract and are not reproduced because they are not the learned planning
interface.

\paragraph{Initial Strategy Planner.}
The initial-planning prompt receives the public RTL description, module
signature, and the public testbench when one is provided by the benchmark. It
asks for a complete Strategy Sketch and explicitly prohibits RTL or
workflow-code generation:
\begin{promptbox}{Prompt 1: Initial Strategy Planner}
\footnotesize\ttfamily\raggedright
\noindent\textbf{System:} You are a compact verification-aware RTL StrategySketch planner. Infer decisions only from the public task inputs. Return one object conforming to the supplied StrategySketch response schema.

Set the task profile and one workflow family; identify semantic risks; score the utility of decomposition, simulation, synthesis, formal checking, and waveform localization; allocate candidates and repair effort within the supplied bounds; select permitted tools; and preserve all module, interface, clock, reset, and protocol constraints.

Output JSON only. Do not emit RTL, WorkflowSpec, free-form rationale, Markdown, or claims based on hidden tests or reference implementations. Do not write workflow code.\par
\medskip
\noindent\textbf{User:} Given this RTL spec, emit a StrategySketch JSON.\par
\hangindent=1em\hangafter=1 Specification: <public description>\par
\hangindent=1em\hangafter=1 Module interface: <required signature>\par
\hangindent=1em\hangafter=1 Public testbench: <optional benchmark-provided testbench>
\end{promptbox}
The output schema contains difficulty, task profile, workflow family,
verification utility, resource and tool policy, and constraints. Reference RTL
and final verdicts are excluded from this prompt.

\paragraph{Feedback-conditioned Strategy revision.}
The revision prompt receives the same public specification, the incumbent
Strategy Sketch, and a normalized bounded execution state. The state contains
the failure signature and history, public simulation progress and failed
tests, available waveform divergence, the previous workflow and final RTL,
candidate-attempt metadata, and already-tried families. Its output is a typed
sparse strategy update:
\begin{promptbox}{Prompt 2: Feedback-Conditioned Strategy Revision}
\footnotesize\ttfamily\raggedright
\noindent\textbf{System:} The fixed controller has selected outer-loop replanning. Revise strategy only where the bounded execution evidence shows that the incumbent workflow was mis-specified, non-diagnostic, or exhausted. Return one sparse strategy\_delta object conforming to the supplied response schema. Include only changed fields, preserve interface and tool constraints, and keep all resource values within their declared bounds.

Preserve the incumbent workflow\_family (omit workflow\_family from strategy\_delta) unless the execution evidence and specification clearly prove the incumbent workflow\_family misclassified the task's design type; when the incumbent family already matches the task but tools or repair strategy failed, keep workflow\_family unchanged and instead adjust strategy controls (such as workflow\_style, use\_localizer, use\_synthesis, use\_formal, use\_planner, required\_checks, optional\_checks, or constraints) while avoiding previously failed workflow actions.

Output JSON only. Do not repeat unchanged fields; do not select repair, replan, or stop; and do not emit RTL, WorkflowSpec, or free-form text.\par
\medskip
\noindent\textbf{User:} The fixed controller selected outer-loop replanning. Emit the StrategySketch field update that should be applied before realizing the replacement workflow.\par
\hangindent=1em\hangafter=1 Spec: <public RTL spec>\par
\hangindent=1em\hangafter=1 Incumbent StrategySketch: <StrategySketch>\par
\hangindent=1em\hangafter=1 Execution state: <failure signature, public progress, localized evidence, attempt history, remaining budget>
\end{promptbox}
The fixed controller selects repair, outer-loop replanning, or termination.
Only after it selects replanning does the Planner decide which strategy fields
to change; the Planner neither chooses the control action nor edits the
incumbent RTL or executable orchestration code.

\paragraph{Workflow Realizer.}
The Realizer receives the public task, normalized Strategy Sketch, compiled
family contract, and, during replanning, the bounded execution state. It emits
only WorkflowSpec JSON:
\begin{promptbox}{Prompt 3: Workflow Realizer}
\footnotesize\ttfamily\raggedright
\noindent\textbf{System:} You are an RTL Workflow Realizer. Convert the normalized StrategySketch into one executable contract represented as WorkflowSpec JSON. Use only approved agent roles and EDA interfaces. Preserve the selected family, module interface, and all task constraints.

Specify agent roles and dependencies, an ordered conditional tool schedule, typed evidence producers and consumers, evidence-targeted repair policy, public stopping condition, conservative fallback, and resource limits. Every evidence consumer must depend on its producer; tool calls and repair rounds must respect the StrategySketch switches and bounds.

Return JSON only using: family, agent\_roles, tool\_schedule, evidence\_schema, repair\_policy, stop\_condition, fallback, and limits. Do not emit RTL, Python, shell commands, Markdown, or free-form text.\par
\medskip
\noindent\textbf{User:} Generate a WorkflowSpec JSON for this RTL task.\par
\hangindent=1em\hangafter=1 Task: <description, module\_signature, testbench availability>\par
\hangindent=1em\hangafter=1 Strategy: <normalized StrategySketch>\par
\hangindent=1em\hangafter=1 Family contract: <semantic object, evidence, repair target>\par
\hangindent=1em\hangafter=1 Template: <sketch-derived valid WorkflowSpec JSON shape>\par
\hangindent=1em\hangafter=1 Replan state: <optional bounded execution state>
\end{promptbox}
The user prompt also appends explicit binding rules and a sketch-derived valid
WorkflowSpec JSON shape: the family must equal the normalized Strategy Sketch
family, tool selection is bound to the strategy's resource switches, the
interface-contract stage is mandatory, limits and repair rounds are bound to
the strategy, and the fallback records \texttt{online\_replan} and
\texttt{do\_not\_repeat\_family}. The validated WorkflowSpec is then rendered
deterministically; the Realizer outputs only validated WorkflowSpec JSON.

\section{Additional Experimental Results}
\label{app:additional-results}

\subsection{Training Sensitivity}

\begin{figure*}[t]
    \centering
    \includegraphics[width=0.88\textwidth]{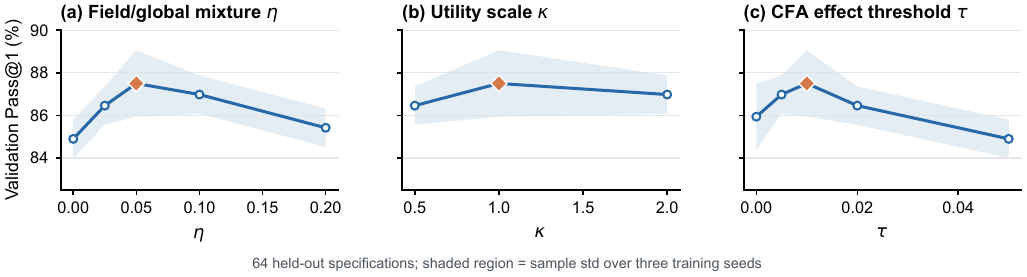}
    \caption{Sensitivity on 64 held-out CFA validation specifications under a
    fixed local evaluation stack. Curves report mean Pass@1 over three training
    seeds; shaded regions denote sample standard deviation, and diamonds mark
    the reported settings.}
    \label{fig:app-sensitivity}
\end{figure*}

Figure~\ref{fig:app-sensitivity} varies one training choice at a time while
holding the other two at their reported values. The selected configuration
$\eta=0.05$, $\kappa=1$, and $\tau=0.01$ obtains 87.50\% validation Pass@1.

The tested neighboring settings are at most 1.04 points lower for $\kappa$ and
for the central $\eta$ and $\tau$ values. Setting $\eta=0$ removes global
sketch-level credit, whereas $\tau=0.05$ filters more field effects; both yield
larger decreases. Thus, the selected point lies in a locally stable region of
the tested one-factor ranges.

\subsection{Training-Matched Strategy Representation Control}
\label{app:rep-control}

To isolate the contribution of the RTL-specific Strategy Sketch from the
presence of a separately trained 3B Planner, we conduct a three-arm controlled
comparison in which equally trained Planners emit (i) the typed RTL Strategy
Sketch, (ii) a generic typed plan matching the Sketch in JSON format and field
count while omitting RTL-specific semantic risks and workflow-family labels, or
(iii) WorkflowSpecs directly. We use a structured generic plan rather than a
free-form natural-language plan so that JSON parseability does not confound the
representation comparison. All three arms share the same 3B initialization
(Qwen2.5-Coder-3B-Instruct), supervision budget, SFT and global-GRPO training
schedules, reward definition, execution caps, and inference backbone
(\texttt{deepseek-v4.1-flash-1017}); because this within-study control uses a
different backbone and global GRPO, absolute pass rates are 1.28 and 2.00
points below the Gemini 3 Pro results in Tables~\ref{tab:main-results} and~\ref{tab:ablation} of the main paper.

Table~\ref{tab:three-arm-representation} reports Pass@1 across three paired
runs on VerilogEval-v2-ext (209 tasks) and RTLLM-v2 (50 tasks). Under matched
Planner training and execution budgets, the RTL Strategy Sketch outperforms the
generic typed plan by 8.13 and 8.67 percentage points and outperforms direct
WorkflowSpec prediction by 11.80 and 9.34 percentage points.

\begin{table}[t]
    \centering
    \small
    \setlength{\tabcolsep}{3pt}
    \begin{tabular*}{\columnwidth}{@{\extracolsep{\fill}}lcc@{}}
        \toprule
        \textbf{Trained Planner Output} & \textbf{VerilogEval-v2-ext} & \textbf{RTLLM-v2} \\
        \midrule
        RTL Strategy Sketch & \textbf{93.30} & \textbf{88.67} \\
        Generic typed plan & 85.17 & 80.00 \\
        Direct WorkflowSpec & 81.50 & 79.33 \\
        \bottomrule
    \end{tabular*}
    \caption{Training-matched three-arm representation control (Pass@1 \%,
    mean over 3 runs on 209 VerilogEval-v2-ext and 50 RTLLM-v2 tasks,
    \texttt{deepseek-v4.1-flash-1017} backbone).}
    \label{tab:three-arm-representation}
\end{table}

\subsection{Budget-Matched Continuation Control for Outer-Loop Replanning}
\label{app:budget-replan}

To separate the effect of outer-loop strategy revision from additional
computation, we evaluate a budget-matched continuation control on 100 frozen
failure checkpoints. All three continuation arms start from the exact same
failed states and receive identical remaining budgets; critically, the
replanning arm includes its own Strategy Planner and Workflow Realizer
overhead inside the shared remaining budget.

As shown in Table~\ref{tab:budget-matched-replan}, revising the strategy and
continuing execution (\emph{Replan + continue}) solves 40/100 frozen failure
cases, improving by 11 cases over allocating the same budget to continued
inner-loop repair (\emph{Repair}, 29/100) and by 15 cases over restarting
under the incumbent workflow (\emph{Restart}, 25/100).

\begin{table}[t]
    \centering
    \small
    \setlength{\tabcolsep}{8pt}
    \begin{tabular}{@{}lcc@{}}
        \toprule
        \textbf{Continuation Policy} & \textbf{Pass@1} & \textbf{Replan Gain} \\
        \midrule
        \textbf{Replan + continue} & \textbf{40/100} & -- \\
        Repair (incumbent workflow) & 29/100 & +11 \\
        Restart (incumbent workflow) & 25/100 & +15 \\
        \bottomrule
    \end{tabular}
    \caption{Budget-matched continuation comparison from 100 identical frozen
    failure states. The replanning arm accounts for Planner and Realizer costs
    within the shared remaining budget.}
    \label{tab:budget-matched-replan}
\end{table}

\subsection{Open-Source Local and Lightweight Backbones}
\label{app:open-local-backbones}

Table~\ref{tab:open-local-tiers} evaluates RTLStrategist on VerilogEval-v2-ext with open-weight local models (iCoder-27B in Q6\_K and BF16 precision, and Qwen4-35B-A3B) alongside DeepSeek-V4.1-Flash.
RTLStrategist lifts local open-weight models by +11.0 to +17.2 percentage points over direct RTL generation---reaching up to 92.34\% overall and 100.00\% on the Easy tier---enabling fully local workers to match or surpass strong closed-source LLMs across all difficulty tiers.

\begin{table*}[t]
\centering
\small
\setlength{\tabcolsep}{7pt}
\begin{tabular}{@{}lcccc@{}}
\toprule
\textbf{Method} &
\textbf{Easy (51)} &
\textbf{Medium (91)} &
\textbf{Hard (67)} &
\textbf{Overall (209)} \\
\midrule
\multicolumn{5}{@{}l}{\textbf{\textit{Direct RTL generation}}} \\
DeepSeek-V4.1-Flash & 96.08 & 87.91 & 73.13 & 85.17 \\
iCoder-27B (Q6\_K) & 86.27 & 78.02 & 59.70 & 74.16 \\
iCoder-27B (BF16) & 94.12 & 81.32 & 59.70 & 77.51 \\
Qwen4-35B-A3B & 92.16 & 75.82 & 61.19 & 75.12 \\
\midrule
\multicolumn{5}{@{}l}{\textbf{\textit{RTLStrategist}}} \\
RTLStrategist (w.\ DeepSeek-V4.1-Flash) & \textbf{100.00} & \textbf{95.60} & \textbf{91.04} & \textbf{95.22} \\
RTLStrategist (w.\ iCoder-27B Q6\_K) & 98.04 & 89.01 & \underline{88.06} & 90.91 \\
RTLStrategist (w.\ iCoder-27B BF16) & \textbf{100.00} & 87.91 & 80.60 & 88.52 \\
RTLStrategist (w.\ Qwen4-35B-A3B) & \textbf{100.00} & \underline{92.31} & 86.57 & \underline{92.34} \\
\bottomrule
\end{tabular}
\caption{VerilogEval-v2-ext Pass@1 (\%) stratified by Veri-Sure difficulty tier. Best results are in \textbf{bold} and second best are \underline{underlined}.}
\label{tab:open-local-tiers}
\end{table*}

\section{End-to-End Case Studies}
\label{app:case-studies}

We present two evaluation traces illustrating the complementary adaptation paths
from the main paper: a localized inner-loop repair and an outer-loop strategy
revision. Both tasks are excluded from training-data construction. For each
trace, we summarize the public specification, normalized Strategy Sketch,
validated workflow specification (roles, tool schedule, evidence flow, repair
policy, and stopping rule), intermediate RTL outcomes, EDA evidence,
role-scoped token counts, and final official verdict.

\subsection{Inner-Loop Repair: Procedural Mux Output}
\label{app:case-inner-repair}

\texttt{Prob039\_always\_if} specifies a two-to-one multiplexer with six
one-bit ports. The circuit must be implemented twice, once by continuous
assignment and once by a procedural \texttt{if}, and selects input \texttt{b}
only when both select inputs are asserted.

\paragraph{Initial strategy and workflow.}
The Planner assigns STANDARD difficulty and the Boolean family, treating the task as combinational, stateless, and pure logic. The dual implementation requirement and the declaration needed
for the procedural output are the principal complexity drivers. Simulation and
synthesis utilities are 0.82 and 0.55, while formal, localization, and
decomposition utilities are 0.08, 0.18, and 0.08. The sketch permits up to two
candidate trajectories and two repair rounds, requires simulation, permits
synthesis, and stops on \texttt{simulation\_pass}; it also preserves all ports,
forbids unnecessary helper modules, and does not request reset checking. The
Realizer consequently instantiates an RTL designer/repairer, simulator, and
synthesizer, while disabling formal checking, decomposition, and waveform
localization.

\paragraph{Execution and repair.}
Verilator reports \texttt{PROCASSWIRE} at both assignments to
\texttt{out\_always}: the signal is declared as a wire but written inside an
\texttt{always} block. Because the diagnostic identifies both the responsible
signal and its exact source lines, the fixed controller selects inner-loop
repair without requesting waveform localization or strategy revision. The
repairer changes \texttt{output out\_always} to
\texttt{output reg out\_always}; port names, Boolean expressions, and control
structure remain unchanged.

\paragraph{Outcome.}
The second Verilator execution passes simulation, Yosys
synthesizes the design to two cells, and the terminal candidate passes official
evaluation.
The first candidate trajectory terminates after one generation call and one
repair call, consuming 993 input and 201 output RTL-worker tokens and three EDA
calls. The second permitted trajectory is not launched, and no outer
replanning occurs. The execution evidence path is therefore:
\begin{equation}
\begin{aligned}
\textsc{Design}
&\rightarrow
\textsc{Verilator}_{\mathrm{PROCASSWIRE}}
\rightarrow
\textsc{One\mbox{-}Line\ Repair}\\
&\rightarrow
\textsc{Verilator}_{\mathrm{pass}}
\rightarrow
\textsc{Yosys}_{\mathrm{pass}}.
\end{aligned}
\end{equation}
This trace isolates the intended role of the inner loop: when EDA evidence
identifies a concrete RTL object and failure mechanism, the system edits that
object under the incumbent workflow instead of changing the strategy.

\subsection{End-to-End Learned Replanning: Refining an Under-Specified FSM Strategy}
\label{app:case-outer-replan}

This case exposes the complete outer-loop path on
\texttt{Prob151\_review2015\_fsm}: failed execution produces structured
evidence, the trained Planner generates a sparse Strategy Sketch revision, and
the Realizer instantiates and executes a new WorkflowSpec. The controller only
detects non-diagnostic evidence and repair stagnation and requests replanning;
it neither chooses the revised strategy fields nor edits the RTL. The case uses the revision-capable
Qwen2.5-Coder-3B-Instruct Planner with SFT and GRPO-CFA, a GPT-4o mini worker
and Realizer, and seed 42, matching the corresponding main-experiment
backbone configuration.

\paragraph{Task and initial strategy.}
The design detects the serial pattern \texttt{1101}, asserts
\texttt{shift\_ena} for exactly four cycles, asserts \texttt{counting} until
\texttt{done\_counting}, and then holds \texttt{done} until \texttt{ack}. It
uses an active-high synchronous reset. The initial sketch correctly assigns
COMPLEX difficulty and the FSM family, reflecting the overlapping sequence recognizer,
four-cycle shifting phase, completion handshake, output-hold behavior, and
synchronous-reset semantics. Consistent with the main-paper launch defaults,
it permits up to four candidate trajectories and three inner-loop repair
rounds. Its weakness is not task-category prediction: the sketch represents
the design as a generic stateful FSM, assigns low utility to state/output
localization, and requires only aggregate simulation evidence. The Realizer
therefore emits a \texttt{direct\_sim\_refine} WorkflowSpec with no phase-level
diagnostic path.

\paragraph{Initial execution evidence.}
The initial workflow performs direct RTL generation, Verilator simulation, one
generic repair, and re-execution. Static inspection shows that the candidate
attempts to represent five symbolic phases with a two-bit state register,
necessarily aliasing at least two phases, and mixes sequential and
combinational assignments to the shift counter. Public simulation exposes an
asynchronous implementation of the required synchronous reset and insufficient
prefix state for distinguishing \texttt{1101}; after the generic repair,
Verilator reports a non-convergent active region. These mutually consistent
signals implicate the phase and transition representation rather than an
isolated expression. The fixed controller observes no specification-consistent
progress and requests one outer replan after the first repair, leaving two of
the three permitted repair rounds available.

\paragraph{Planner revision and workflow regeneration.}
Conditioned on the incumbent sketch and accumulated execution state, the
Planner retains COMPLEX difficulty and the FSM family while revising only the
under-specified fields. It introduces phase-structured task attributes, adds
overlapping-prefix, transition-completeness, exact-duration, and handshake
risks, raises simulation and localization utilities to 0.90 and 0.75, and
requires first-divergence state/output evidence. Candidate and repair ceilings
remain unchanged; the regenerated workflow inherits the two repair rounds left
after the initial attempt. Table~\ref{tab:fsm-delta-interpretation} lists the
actual Strategy Sketch fields changed by the sparse delta, rather than the
downstream WorkflowSpec consequences.

\begin{table*}[t]
    \centering
    \small
    \setlength{\tabcolsep}{4.5pt}
    \begin{tabular}{@{}p{0.18\textwidth}p{0.22\textwidth}p{0.22\textwidth}p{0.29\textwidth}@{}}
        \toprule
        \textbf{Strategy field} & \textbf{Before} & \textbf{After} &
        \textbf{Supporting evidence} \\
        \midrule
        Task profile & Generic stateful FSM & Phase-structured FSM
        with sequence, shift, count, and acknowledge phases & Aliased phases
        and incorrect phase changes make state organization the dominant
        failure. \\
        \midrule
        Risk tags & Reset and generic timing & Adds overlapping
        prefix, transition completeness, exact duration, and handshake hold &
        Reset mismatch, insufficient prefix memory, and conflicting updates
        match these risks. \\
        \midrule
        Simulation utility & Aggregate simulation &
        0.90 with phase-boundary checks & Aggregate pass/fail feedback does not
        identify the first incorrect transition. \\
        \midrule
        Localization utility & Low; disabled & 0.75;
        enabled & State/output traces expose the first cycle at which the
        implementation diverges. \\
        \midrule
        Required evidence & Final simulation status &
        First divergent phase, state, and output obligation & Targeted repair
        requires evidence that identifies the responsible transition or
        boundary. \\
        \bottomrule
    \end{tabular}
    \caption{Evidence-supported sparse revision for the FSM case. Nested schema
    paths are abbreviated to semantic field labels.}
    \label{tab:fsm-delta-interpretation}
\end{table*}
\FloatBarrier

The Realizer maps this revised strategy to a different WorkflowSpec; this
workflow change is a consequence of the Planner delta, not part of the delta
itself. The new contract extracts phase states, transition conditions, and
cycle-sensitive output obligations; constructs a state/output table; generates
separate state-register, next-state, output, and shift-phase logic; simulates
state and output traces; localizes the first divergence; and targets the
responsible transition, boundary, output-hold condition, or reset behavior.
The executable checks require \texttt{shift\_ena} to remain asserted for the
four cycles immediately following recognition of \texttt{1101}, then require
\texttt{counting} until \texttt{done\_counting} is sampled high, require
\texttt{done} to remain asserted until \texttt{ack}, and verify that reset
asserted at the active clock edge synchronously restores the sequence-search
state and inactive outputs.

\paragraph{Matched downstream-budget repair-only control.}
Starting from the same failed candidate and accumulated evidence, a matched
control retains the initial Strategy Sketch and WorkflowSpec. Both post-fork
branches use the two repair rounds remaining under the original three-round
ceiling, share the checkpoint, evidence, attempt history, worker, Realizer,
sampling settings, and seed, and operate under the same remaining downstream
budget cap of 7,200 RTL-worker tokens and six EDA calls (excluding the Planner
and Realizer calls used to regenerate the workflow). The repair-only branch reaches a simulation pass rate of 0.60 but remains
incorrect, whereas the replanned branch reaches 1.00 and passes official
evaluation.

This single-case comparison illustrates the operational chain from execution
evidence to sparse strategy revision, regenerated WorkflowSpec, and changed
outcome.
\FloatBarrier

\section{SEA Metric and Eligibility Details}

This section expands the SEA definitions in the main paper. We first establish
the properties of the task--evidence alignment score, then give the exact
repeated-run RASE estimator and its decomposition, and finally specify
inter-annotator agreement and RTR aggregation.

\subsection{Risk--Evidence Alignment}

The shared risk space is
\begin{equation}
\begin{aligned}
\mathcal{K}=\{&\text{width},\text{signedness},\text{overflow},\text{special},
\text{combinational},\\
&\text{state},\text{timing},\text{protocol},\text{storage},\text{reset}\}.
\end{aligned}
\label{eq:risk-space}
\end{equation}
Risk vectors are method-independent. Evidence mappings specify which risks can
be supported by public execution-time simulation, waveform localization,
synthesis, and bounded formal counterexamples, together with reliability
weights. Both the risk annotations and the mappings are fixed before method
comparison and applied to observable artifacts from every system without using
method-specific self-reports. For evidence set $E_{m,t}$, repeated events use
the saturated aggregation from the main paper,
\begin{equation}
a_{m,t,k}=1-\prod_{e_j\in E_{m,t}}(1-\rho_jv_{j,k}),
\label{eq:app-evidence-aggregation}
\end{equation}
where $v_{j,k}$ is the event's support for risk $k$ and $\rho_j$ is its
reliability. This aggregation is a bounded support score rather than a claim
that EDA events are probabilistically independent. If current support for risk
$k$ is $a_k$ and a new event has effective support $x=\rho_jv_{j,k}$, then
\begin{equation}
a'_k-a_k=(1-a_k)x\geq 0.
\label{eq:app-evidence-marginal}
\end{equation}
Hence $a_{m,t,k}\in[0,1]$, evidence accumulation is monotone, and the marginal
increment decreases as existing support approaches one. Repeated calls still
consume tokens and are visible in the token denominator; unnecessary optional
evidence also lowers precision.

For completeness, the coverage, precision, and alignment terms are
\begin{equation}
c_{m,t}=\frac{r_t^\top a_{m,t}}{\lVert r_t\rVert_1+\varepsilon_0},\qquad
p_{m,t}=\frac{r_t^\top a_{m,t}}{\lVert a_{m,t}\rVert_1+\varepsilon_0},
\label{eq:app-coverage-precision}
\end{equation}
\begin{equation}
\alpha_{m,t}=\frac{2c_{m,t}p_{m,t}}
{c_{m,t}+p_{m,t}+\varepsilon_0}.
\label{eq:app-alignment}
\end{equation}
Because $r_t,a_{m,t}\in[0,1]^K$, all three quantities lie in $[0,1]$.
The fixed $\varepsilon_0=10^{-8}$ is only a numerical stabilizer: an empty denominator is
assigned score zero. In particular, no acquired evidence or no overlap between
required and supported risks gives $\alpha_{m,t}=0$. A high alignment score
requires both coverage of required risks and precision against irrelevant
evidence; neither component alone is sufficient. Missing required evidence and
unnecessary optional tool calls are also reported directly so that RASE@1M is
interpreted together with these components.

\subsection{Exact RASE Estimator and Decomposition}

The six RASE strata use one fixed, method-independent semantic-family
annotation per task. Thus, $\mathcal{T}_f$ is identical across systems and does
not depend on whether a method predicts, revises, or exposes a workflow family.
This equal-weight macro partition prevents a large semantic family from
dominating the reported efficiency rate.

The main-paper notation suppresses the repeated-run index. For the reported
$R=3$ runs, define
$\mathcal{Z}_f=\{(t,h):t\in\mathcal{T}_f,\ h\in\{1,\ldots,R\}\}$ and
$n_f=|\mathcal{Z}_f|$. The pooled reporting-stratum estimator is
\begin{equation}
\begin{aligned}
\widehat{\mathrm{RASE}}_{m,f}
&=N_0\frac{\sum_{(t,h)\in\mathcal{Z}_f}
Y_{m,t,h}\alpha_{m,t,h}}
{\sum_{(t,h)\in\mathcal{Z}_f}N_{m,t,h}},\\
\widehat{\mathrm{RASE}}_m&=\frac{1}{|\mathcal{F}|}
\sum_{f\in\mathcal{F}}\widehat{\mathrm{RASE}}_{m,f}.
\end{aligned}
\label{eq:app-rase-estimator}
\end{equation}
Pooling before division measures aligned successful solutions per total token
use and avoids the instability of averaging run-level ratios. It is exactly the
main-paper definition after expanding each task sum over repeats.

To expose the factors in each stratum, let
\begin{equation}
\begin{aligned}
n^+_{m,f}&=\sum_{(t,h)\in\mathcal{Z}_f}Y_{m,t,h},\qquad
P_{m,f}=\frac{n^+_{m,f}}{n_f},\\
\bar N_{m,f}&=\frac{1}{n_f}
\sum_{(t,h)\in\mathcal{Z}_f}N_{m,t,h},
\end{aligned}
\label{eq:app-rase-counts}
\end{equation}
and define alignment conditional on success by the explicit zero-success
convention
\begin{equation}
\bar\alpha^+_{m,f}=
\begin{cases}
\displaystyle
\frac{\sum_{(t,h)\in\mathcal{Z}_f}
Y_{m,t,h}\alpha_{m,t,h}}{n^+_{m,f}},
& n^+_{m,f}>0,\\[6pt]
0, & n^+_{m,f}=0.
\end{cases}
\label{eq:app-success-alignment}
\end{equation}
For positive token use, substitution gives the exact identity
\begin{equation}
\widehat{\mathrm{RASE}}_{m,f}
=\frac{N_0P_{m,f}\bar\alpha^+_{m,f}}{\bar N_{m,f}}.
\label{eq:app-rase-decomposition}
\end{equation}
When $n^+_{m,f}>0$, the factors $n^+_{m,f}$ and $n_f$ cancel directly;
when $n^+_{m,f}=0$, both sides equal zero. Unlike the stabilized vector
ratios in Equations~(\ref{eq:app-coverage-precision})--(\ref{eq:app-alignment}), no
$\varepsilon_0$ approximation is needed for this decomposition.

Equation~(\ref{eq:app-rase-decomposition}) decomposes RASE into correctness,
successful-task alignment, and token cost. Holding the other factors fixed, RASE
increases with Pass@1 and successful-task alignment and decreases with token
use. Because $\bar N_{m,f}$ is a cost denominator rather than a probability,
RASE is nonnegative and unbounded ($N_0=10^6$ sets the unit) and should be
interpreted alongside Pass@1, alignment, and raw token counts.

For uncertainty analyses, tasks are resampled with replacement within each
reporting stratum while retaining all three runs of a sampled task as one
cluster. The complete ratios and six-stratum macro-average are recomputed in
each of 10,000 bootstrap replicates; paired method comparisons reuse the same
sampled task clusters. These intervals condition on the fixed annotations and
mappings, whose reproducibility is evaluated separately below.

\subsection{Annotation and Mapping Agreement}

For the multilabel task-risk agreement evaluation, Cohen's $\kappa$ is computed for
each risk dimension and then macro-averaged, so frequent risks cannot dominate
the score. Evidence-to-risk and diff-to-risk agreement use the same
per-dimension binary decisions. Because Cohen's $\kappa$ can be sensitive to label prevalence, we
also report macro-F1; the task-risk, evidence-to-risk, and diff-to-risk evaluations
obtain 0.89, 0.91, and 0.85, respectively.

\subsection{RTR Opportunities, Aggregation, and Boundaries}

An RTR opportunity $q$ begins with failed execution evidence. The failure-risk
vector $g_q$ uses only evidence available at that point, and $u_q$ is inferred
from the immediately subsequent observable RTL diff using the same mapping for
all methods rather than a system's self-declared repair target. The transition
score is
\begin{equation}
\mathrm{RTR}_q=
\frac{2\lVert\min(g_q,u_q)\rVert_1}
{\lVert g_q\rVert_1+\lVert u_q\rVert_1+\varepsilon_0}.
\label{eq:app-rtr-transition}
\end{equation}
It is a continuous Dice-style overlap in $[0,1]$: identical nonzero vectors
approach one, disjoint supports give zero, and differences in support magnitude
reduce the score even when the active risk dimensions agree. If no edit follows
an observed failure, $u_q=\mathbf{0}$ and the opportunity receives zero.

To make the main-paper task macro-average explicit, let $S_{m,t,h}$ contain the
observable failed-evidence events for task $t$ in run $h$, each paired with the
immediately subsequent edit when one exists and with $u_q=\mathbf{0}$ otherwise.
Let $S_{m,t}=\biguplus_{h=1}^{R}S_{m,t,h}$ be their disjoint union across runs.
For every eligible task,
\begin{equation}
\begin{aligned}
\mathrm{RTR}_{m,t}&=\frac{1}{|S_{m,t}|}
\sum_{q\in S_{m,t}}\mathrm{RTR}_q,\\
\mathcal{T}^{\mathrm{opp}}_m&=\{t:|S_{m,t}|>0\},
\end{aligned}
\label{eq:app-rtr-task}
\end{equation}
and the reported method score is
\begin{equation}
\mathrm{RTR}_m=\frac{1}{|\mathcal{T}^{\mathrm{opp}}_m|}
\sum_{t\in\mathcal{T}^{\mathrm{opp}}_m}\mathrm{RTR}_{m,t}.
\label{eq:app-rtr-method}
\end{equation}
This two-stage aggregation gives each eligible task equal weight rather than
allowing long repair trajectories to dominate. One-shot passes create no
revision opportunity. A trace with an observed failure but no subsequent edit
remains eligible and contributes zero, whereas a final-only external baseline
is undefined because it exposes neither the pre-edit evidence nor the next
diff. Because the final verdict does not enter $g_q$ or $u_q$, RTR evaluates whether the
next edit targets the diagnosed risk independently of whether that edit
immediately solves the task.

\subsection{Worked Risk-Targeted Revision Example}
\label{app:rtr-worked-example}

Task \texttt{Prob058\_alwaysblock2} provides an inspectable RTR transition. It
implements the same XOR function with a continuous assignment, a combinational
\texttt{always} block, and a clocked \texttt{always} block. The initial RTL
writes \texttt{out\_always\_comb} procedurally even though the public output is
a wire. Verilator therefore reports a \texttt{PROCASSWIRE} error at the exact
assignment and returns no behavioral waveform because compilation fails.

The next observable edit introduces an internal register
\texttt{out\_always\_comb\_reg}, redirects the combinational block to this
register, and continuously assigns the register to the public output. It does
not alter the XOR equation, sequential output, clock edge, or module
interface. Because compilation fails before any behavioral trace is produced,
the fixed evidence-to-risk mapper activates only the directly diagnosed
combinational category:
\begin{equation}
g_q=(0,0,0,0,0.35,0,0,0,0,0),
\end{equation}
and the method-independent diff mapper yields
\begin{equation}
u_q=(0,0,0,0,0.55,0,0,0,0,0),
\end{equation}
using the risk ordering in Equation~(\ref{eq:risk-space}). Applying
Equation~(\ref{eq:app-rtr-transition}), with the numerical stabilizer omitted at
the displayed precision, gives
\begin{equation}
\mathrm{RTR}_q=
\frac{2\lVert\min(g_q,u_q)\rVert_1}
{\lVert g_q\rVert_1+\lVert u_q\rVert_1+\varepsilon_0}
\approx\frac{2(0.35)}{0.35+0.55}=0.7778.
\end{equation}
The score is below one even though both vectors activate the same risk because
RTR also reflects the mismatch between evidence and edit-support magnitudes.
The repaired candidate subsequently passes Verilator, synthesizes in Yosys to
one flip-flop and one XOR cell, and passes official evaluation. This
example also illustrates why RTR is transition-level rather than an outcome
score: it credits the semantic correspondence between the preceding evidence
and the next edit, while correctness remains measured separately by the
official verdict.

\end{document}